\documentclass[10pt,twocolumn]{article}
\pdfoutput=1
\usepackage[letterpaper,top=1.0in,bottom=1.0in,left=0.75in,right=0.75in,columnsep=0.25in]{geometry}
\usepackage[T1]{fontenc}
\usepackage[utf8]{inputenc}
\usepackage{times}

\usepackage{microtype,graphicx,booktabs,amsmath,amssymb,mathtools,multirow,array,enumitem,xcolor}
\usepackage[numbers,sort&compress]{natbib}
\usepackage{caption}

\definecolor{inkblue}{HTML}{1B4965}

\AtBeginDocument{%
  \DeclareFontShape{T1}{ptm}{bx}{sc}{<->ssub*ptm/bx/n}{}%
  \DeclareFontShape{T1}{ptm}{m}{scit}{<->ssub*ptm/m/sc}{}%
  {\ttfamily\selectfont}\DeclareFontShape{T1}{lmtt}{bx}{n}{<->ssub*lmtt/b/n}{}%
}

\usepackage[colorlinks=true,linkcolor=inkblue,citecolor=inkblue,urlcolor=inkblue]{hyperref}

\makeatletter
\renewcommand\section{\@startsection{section}{1}{\z@}{-1.85ex \@plus -0.4ex \@minus -0.2ex}{0.75ex \@plus 0.15ex}{\normalfont\large\bfseries\raggedright}}
\renewcommand\subsection{\@startsection{subsection}{2}{\z@}{-1.40ex \@plus -0.3ex \@minus -0.15ex}{0.50ex \@plus 0.12ex}{\normalfont\normalsize\bfseries\raggedright}}
\renewcommand\paragraph{\@startsection{paragraph}{4}{\z@}{0.62ex \@plus 0.15ex \@minus 0.1ex}{-0.65em}{\normalfont\normalsize\bfseries}}
\makeatother

\newcommand{\TRIDENT}{\textsc{Trident}}
\newcommand{\TRIDENTTwoG}{\textsc{Trident-2G}}
\newcommand{\TRIDENTThreeG}{\textsc{Trident-3G}}
\newcommand{\TRIDENTDisagg}{\textsc{Trident-Disagg}}
\newcommand{\R}{\mathbb{R}}
\newcommand{\E}{\mathbb{E}}
\newcommand{\KL}{\mathrm{KL}}
\newcommand{\HoldoutRunOneStockMicro}{68.9\%}
\newcommand{\HoldoutRunOneTwoGMicro}{71.1\%}
\newcommand{\HoldoutRunOneTwoGMicroDelta}{+2.20\,\text{pp}}
\newcommand{\HoldoutRunOneTwoGMicroCI}{\ensuremath{[-1.89,\,+6.29]\,\text{pp}}}
\newcommand{\HoldoutRunOneTwoGMacroDelta}{+3.83\,\text{pp}}
\newcommand{\HoldoutRunOneTwoGMacroCI}{\ensuremath{[-0.50,\,+8.20]\,\text{pp}}}
\newcommand{\HoldoutRunOneTwoGMcNemarP}{0.36}
\newcommand{\HoldoutKFiveStockWall}{\ensuremath{568.0\pm7.1\,\text{s}}}
\newcommand{\HoldoutKFiveTwoGWall}{\ensuremath{543.9\pm6.8\,\text{s}}}

\newcommand{\HoldoutRunOneThreeGvsTwoGMicroCI}{\ensuremath{[-3.46,\,+4.09]\,\text{pp}}}
\newcommand{\HoldoutRunOneThreeGvsTwoGMcNemarP}{1.00}

\newcommand{\HoldoutRunOneDisaggMcNemarP}{0.22}
\newcommand{\DevRunOneTwoGMicroCI}{\ensuremath{[-1.69,\,+7.46]\,\text{pp}}}
\newcommand{\DevRunOneTwoGMcNemarP}{0.26}

\newcommand{\DevRunOneThreeGvsTwoGMcNemarP}{1.00}
\newcommand{\DevTwoGDPvsStockDPP}{0.26}
\newcommand{\DevTwoGDPvsDisaggP}{0.85}
\newcommand{\DevDisaggvsStockDPP}{0.40}
\newcommand{\AblPStockDraft}{0.036}
\newcommand{\AblPStockDraftHolm}{0.32}
\newcommand{\AblPDoubleDPO}{0.072}
\newcommand{\AblPDoubleDPOHolm}{0.58}

\newcommand{\HorizonPFiveTwelve}{0.24}
\newcommand{\HorizonPFifteenThirtySix}{0.15}
\newcommand{\HorizonPTwentyFiveSixty}{0.073}
\newcommand{\HorizonPFortyNinetySix}{0.32}
\newcommand{\HorizonPPostThink}{0.31}
\newcommand{\HorizonPCtrlLock}{0.20}
\newcommand{\HoldoutTableRows}{Official SGLang Stock ($1{\times}\text{H200}$, $K{=}5$) & 18 & 85 & 29 & 40 & 47 & 68.87\% (219) & 70.49\% & --- & --- & $568.0\pm7.1$ \\ \TRIDENTTwoG{} ($1{\times}\text{H200}$, $K{=}5$) & 21 & 85 & 32 & 40 & 48 & 71.07\% (226) & 74.32\% & $+2.20$ $[-1.89, +6.29]$ & $0.36$ & $\mathbf{543.9\pm6.8}$ \\ \TRIDENTThreeG{} ($1{\times}\text{H200}$, $K{=}1$) & 22 & 87 & 30 & 40 & 48 & 71.38\% (227) & 74.28\% & $+2.52$ $[-1.26, +6.29]$ & $0.24$ & $574.5$ \\ \midrule \TRIDENTDisagg{} ($2{\times}\text{H200}$, 1:1, $K{=}1$)$^\dagger$ & 22 & 87 & 29 & 41 & 49 & 71.70\% (228) & 74.51\% & $+2.83$ $[-0.94, +6.92]$ & $0.22$ & $426.4$ (144/426) \\}
\newcommand{\DevTwoGDPRow}{\TRIDENTTwoG{}-DP (Symmetric) & $2{\times}\text{H200}$, Data-Parallel 2G & 214 (72.54\%) & 73.21 & \textbf{285.4s} & --- & --- & --- & --- & --- & --- & \textbf{13} & \textbf{34} & 24 & 33 & 47 & 29 & 16 & 39 & 26 \\}
\newcommand{\ZeroTrigDecTps}{439.5}
\newcommand{\ZeroTrigSteadyDecTps}{803.3}
\newcommand{\ZeroTrigMsPerCyc}{14.32\,\text{ms}}
\newcommand{\ZeroTrigDeltaUs}{+358.5\,\mu\text{s}}
\newcommand{\WhiteboxFlipPct}{50.94\%}
\newcommand{\WhiteboxCtrlFlipPct}{3.06\%}

\newcommand{\WhiteboxStructPct}{17.04\%}
\newcommand{\WhiteboxDiscoursePct}{13.33\%}
\newcommand{\WhiteboxMathCodePct}{11.85\%}
\newcommand{\WhiteboxLexicalPct}{57.78\%}
\newcommand{\WhiteboxCtrlPct}{0.00\%}

\newcommand{\StockDPMicro}{205 (69.49\%)}
\newcommand{\StockDPMacro}{70.02}
\newcommand{\StockDPWall}{309.0s}
\newcommand{\StockDPSafety}{15 & 47}
\newcommand{\StockDPSuites}{25 & 36 & 42 & 27 & 16 & 38 & 21}
\newcommand{\DisaggMicro}{212 (71.86\%)}
\newcommand{\DisaggMacro}{72.21}
\newcommand{\DisaggWall}{339.9s}
\newcommand{\DisaggSafety}{14 & 37}
\newcommand{\DisaggSuites}{24 & 36 & 44 & 29 & 14 & 39 & 26}
\newcommand{\SpectrumRows}{$16$ & $0.522$ & $0.522$ & $0.1490$ & $13.5\times$ & $47.6\%$ & $32.5\%$ \\ $64$ & $0.367$ & $0.367$ & $0.0462$ & $1,348\times$ & $31.0\%$ & $24.2\%$ \\ $128$ & $0.312$ & $0.312$ & $0.0239$ & $4,438\times$ & $23.7\%$ & $20.4\%$ \\ $256$ & $0.261$ & $0.261$ & $0.0111$ & $1,364.6\times$ & $18.2\%$ & $17.2\%$ \\ $1024$ & $0.182$ & $0.182$ & $0.0021$ & $1.1\times$ & $10.1\%$ & $9.4\%$ \\}
\newcommand{\DiagnosticSubsetRows}{\TRIDENTTwoG{} (Baseline 2-Gear) & 47 & 29 & $26\;[1\text{w}/3\text{n}]$ & 102 (78.46\%) & 79.17\% & 0.00\% & 0 & \textbf{275.1s} \\ \TRIDENTThreeG{} ($M{=}0.10$, No Rollback) & 48 & 32 & $20\;[1\text{w}/9\text{n}]$ & 100 (76.92\%) & 75.56\% & 2.16\% & 0 & 304.8s \\ \midrule Intra-Block Rollback (Full Slack Pivot) & 44 & 30 & $22\;[1\text{w}/7\text{n}]$ & 96 (73.85\%) & 73.89\% & 2.64\% & 679 & 327.3s \\ Intra-Block Rollback (Doubt-Gated) & 45 & 30 & $22\;[0\text{w}/8\text{n}]$ & 97 (74.62\%) & 74.44\% & 2.92\% & 664 & 333.3s \\ Intra-Block Rollback (Selective Pivot) & 46 & 31 & $21\;[1\text{w}/8\text{n}]$ & 98 (75.38\%) & 74.72\% & 2.35\% & 167 & 337.6s \\ \midrule Router-Unbound Length Penalty ($M{=}0.10$) & 42 & 30 & $22\;[0\text{w}/8\text{n}]$ & 94 (72.31\%) & 72.78\% & 2.19\% & 0 & 292.1s \\ Router-Unbound Length Penalty ($M{=}0.18$) & 44 & 29 & $22\;[0\text{w}/8\text{n}]$ & 95 (73.08\%) & 73.05\% & 5.14\% & 0 & 304.9s \\}

\title{\textbf{When Step-Level Gains Vanish: Serving Limits of Self-Speculative Decoding and Conditional Recurrence in a Hybrid Block-Diffusion MoE}}
\author{%
  \textbf{Fanzhe Wei}$^{1,*}$ \qquad \textbf{Xing Fang}$^{2,*}$ \qquad \textbf{Tong Li}$^{3}$ \qquad \textbf{Chenyu Wang}$^{1}$ \\[3pt]
  $^{1}$Metask Lab \qquad $^{2}$Alibaba \qquad $^{3}$ByteDance \qquad {\small $^{*}$Equal contribution} \\[2pt]
  {\footnotesize $^{1}$\texttt{fanzhe.wei@metask.ai}, \texttt{rain@metask.ai} \;\; $^{2}$\texttt{fangxing.fx@alibaba.com} \;\; $^{3}$\texttt{litong.hc@bytedance.com}}
}
\date{}

\begin{document}
\maketitle

\begin{abstract}
In overlap-scheduled, shared-cache relaxed self-speculative serving ($\delta=0.60$), step-level microbenchmark and teacher-forced block gains fail to transfer to free-running trajectories. We study this gap with \TRIDENT{} on \texttt{Clover-35B-A3B-Preview}, a hybrid block-diffusion GDN and GQA MoE in Official Clover SGLang. First, under a frozen $17$-token verifier, accepted drafts lie in its local conditional $\delta$-slack set and tested drafter-only adaptation yields no gain, while standard length-normalized preference optimization co-inflates shared-prefix loops. In-place verifier Speculation-Consistent Alignment and contracted $16$-token drafter co-distillation (\TRIDENTTwoG{}, $\gamma=0.25$) lift forced steady decode by $19.7\%$, yet real-trace committed tokens/cycle (${\sim}6.4$) and aggregate \texttt{tok/s} ($+0.05\%$) are invariant: a $4.2\%$ five-boot holdout wall cut ($-7.6\%$ $2{\times}\text{H200}$ DP dev) tracks shorter outputs, with no statistically detectable aggregate holdout accuracy difference ($68.9\%$ to $71.1\%$ micro, $N=318$, $p=0.36$). Second, zero-writeback recurrence (\TRIDENTThreeG{}) lowers teacher-forced $32$-token reference-block NLL ($+0.0275$ nats), yet live $1$-token causal boundary refinement incurs host-sync stalls, batch escalation ($-3.95\,\text{ms/step}$ at $B=32$ compacted), early \texttt{<think>} divergence, graph-path drift, and budget timeouts, with no statistically detectable aggregate holdout accuracy difference ($p=1.00$).
\end{abstract}

\begin{figure*}[t]
    \centering
    \includegraphics[width=0.77\textwidth]{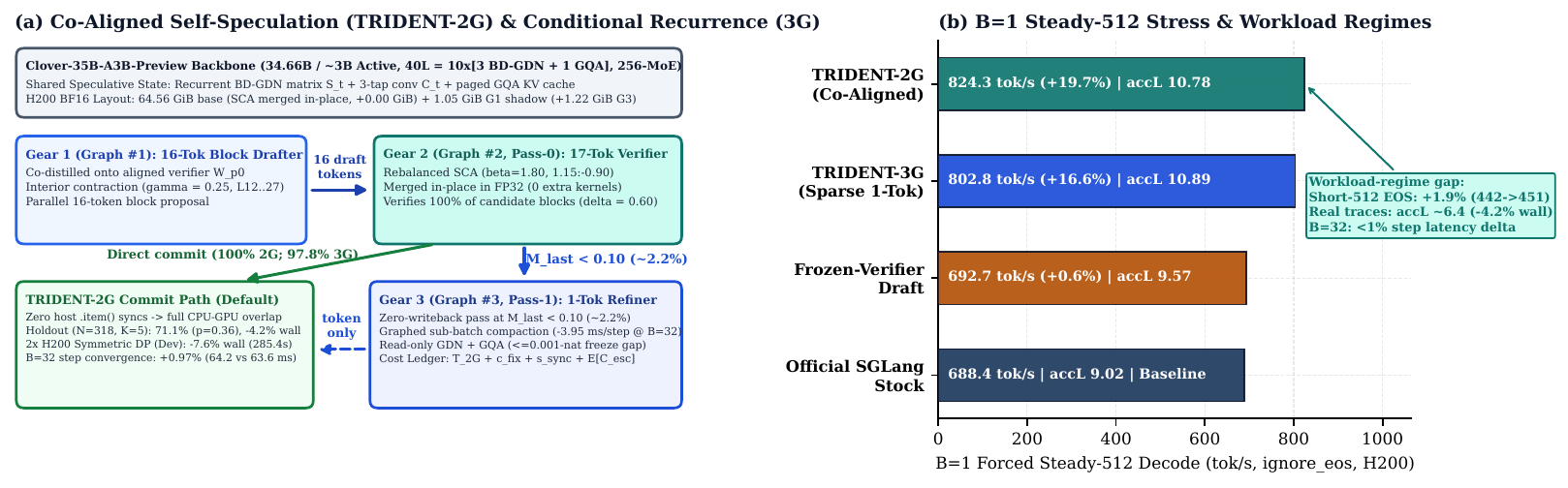}
    \caption{Overview of \TRIDENT{} on \texttt{Clover-35B-A3B-Preview} in Official Clover SGLang ($\delta = 0.60$, H200). (a) \TRIDENTTwoG{} co-aligns Gear~2 (Pass-0, the $17$-token causal verifier evaluating $100\%$ of candidate blocks) via in-place Speculation-Consistent Alignment (SCA, $+0.00\,\text{GiB}$) and Gear~1 (the $16$-token block drafter) via interior contraction ($\gamma = 0.25$, $+1.05\,\text{GiB}$). \TRIDENTThreeG{} adds Gear~3 (Pass-1, an optional $1$-token $28$-layer zero-writeback recurrent refiner at $M_{\text{last}} < 0.10$, ${\sim}2.2\%$ of row-cycles) with graphed sparse sub-batch compaction. (b) Forced steady decoding ($B = 1$, \texttt{ignore\_eos=True}) shows $+19.7\%$ throughput ($688.4 \to 824.3\,\text{tok/s}$, committed tokens/cycle \texttt{accL} $9.02 \to 10.78$), whereas natural-EOS short decode moves $+1.9\%$, real trajectories keep ${\sim}6.4$ committed tokens/cycle ($-4.2\%$ $K = 5$ holdout wall time via shorter outputs), and $B = 32$ reaches step-latency convergence ($+0.97\%$ step-latency delta).}
    \label{fig:architecture}
\end{figure*}

\section{Introduction}
\label{sec:intro}

Hybrid block-diffusion language models combine parallel multi-token block drafting \citep{sahoo2024mdlm,arriola2025bd3lm,nie2025llada,xiang2026retrace}, linear-time Gated Delta Networks (GDN) \citep{yang2025gdn}, grouped-query full attention (GQA), and sparse Mixture-of-Experts (MoE) routing to scale long-horizon chain-of-thought (\texttt{<think>}) reasoning \citep{deepseek2025r1}. In Official Clover SGLang \citep{clover2026,zheng2024sglang}, \texttt{Clover-35B-A3B-Preview} ($34.66\text{B}$ total and ${\sim}3\text{B}$ active parameters) accelerates inference via \emph{relaxed parallel self-speculation} ($\delta = 0.60$). Two static CUDA graphs share one backbone, one recurrent GDN matrix state pool, and one paged GQA KV cache: \emph{Gear~1} (the \emph{$16$-Token Block Drafter}) proposes $16$ candidate tokens in parallel, and \emph{Gear~2} (``Pass-0,'' the \emph{$17$-Token Causal Verifier}) evaluates all $17$ positions simultaneously, committing the longest contiguous prefix whose verifier log-probabilities lie within $\delta$ of the greedy maximum \citep{leviathan2023speculative,bachmann2025judge,narasimhan2025cascades}.

In overlap-scheduled, shared-cache relaxed self-speculative serving, post-training updates and per-token conditional recurrence interact with four runtime mechanisms: relaxed verification coupling, cross-step CPU--GPU scheduler overlap, continuous batching, and read-only speculative caches. Across microbenchmarks, teacher-forced traces, and $1.2\text{M}{+}$ free-running reasoning tokens on \texttt{Clover-35B-A3B-Preview}, we find one unifying theme: \emph{step-level microbenchmark and teacher-forced block gains fail to transfer directly to free-running trajectory-level serving outcomes}.

On the speed side, post-training alignment is often judged on forced-length microbenchmarks (\texttt{ignore\_eos=True}), which isolate peak acceptance capacity. Under a frozen Gear~2 verifier ($\delta = 0.60$), accepted draft tokens must lie in the verifier's local conditional $\delta$-slack set---and our tested drafter-only adaptation yielded no accuracy or wall-time gain---while standard length-normalized anchored preference optimization \citep{rafailov2023dpo,meng2024simpo} has a $9 : -1$ initial gradient ratio that co-inflates shared-prefix \texttt{<think>} loops. Co-aligning Gear~2 in-place and contracting a co-distilled Gear~1 drafter lifts forced steady decode by $+19.7\%$ ($688.4 \to 824.3\,\text{tok/s}$), yet on real reasoning workloads committed tokens/cycle (${\sim}6.4$) and effective aggregate throughput ($+0.05\%$) are invariant; wall-clock savings stem instead from shorter trajectories and fewer unclosed \texttt{<think>} timeouts.

On the conditional-compute side, looped Transformers iterate intermediate layers to refine uncertain tokens \citep{dehghani2019universal,giannou2023looped,geiping2025huginn,zhu2025ouro,bae2025mor}, with recent gains reported on $170\text{M}$--$8\text{B}$ models or writable caches \citep{lee2026loopmdm,basil2026,liu2026loopcd,alodlm2026,loopd2026,zeng2026mimimo,zhang2026loopdistill,xie2026frozenkv,guilhot2026depth}. Inside a self-speculative hybrid server, mutating GDN states or paged KV caches during a secondary pass corrupts subsequent $17$-token verification cycles unless state pools are cloned or block-local snapshots are staged. Zero cache writeback adds $O(1)$ recurrent-state memory with respect to sequence length and pass count, lowering teacher-forced $32$-token reference-block negative log-likelihood (NLL), yet live $1$-token causal boundary refinement on self-generated prefixes collides with host-sync stalls, batched escalation, and early trajectory divergence.

We present \TRIDENT{} (Figure~\ref{fig:architecture}), a two-part systems and mechanistic study of these limits:
\begin{enumerate}[leftmargin=1.35em,itemsep=0.8pt,topsep=1.2pt]
    \item \emph{Co-aligned self-speculation and the workload-regime speed gap (\TRIDENTTwoG{}, \S\ref{sec:trident_2g}):} Forced-decode speedups (\emph{Steady-512}: $+19.7\%$, committed tokens/cycle $9.02 \to 10.78$) do not transfer to natural-EOS short decode (\emph{Short-512}: $+1.9\%$), while batched verification reaches step-latency convergence at $B \ge 16$ ($+0.97\%$ delta at $B = 32$). Merging rebalanced Speculation-Consistent Alignment (\textsc{SCA}, $1.15 : -0.90$, $+0.00\,\text{GiB}$) into Gear~2 with a contracted Gear~1 drafter ($\gamma = 0.25$) cuts wall time by $-4.2\%$ across $5/5$ holdout boots (\HoldoutKFiveStockWall{} $\to$ \HoldoutKFiveTwoGWall{}) and $-7.6\%$ on dev under symmetric $2{\times}\text{H200}$ DP ($309.0 \to 285.4\,\text{s}$) via $-4.2\%$ shorter trajectories and $19\%$--$28\%$ fewer unclosed \texttt{<think>} timeouts, with no statistically detectable aggregate holdout accuracy difference (\HoldoutRunOneStockMicro{} to \HoldoutRunOneTwoGMicro{} micro, $\HoldoutRunOneTwoGMicroDelta{}$, $95\%$ CI \HoldoutRunOneTwoGMicroCI{}, $p = \HoldoutRunOneTwoGMcNemarP{}$, MDE ${\approx}5.8\;\text{pp}$).
    \item \emph{Local block efficacy, cost ledger, and trajectory bifurcation of zero-writeback recurrence (\TRIDENTThreeG{}, \S\ref{sec:trident_3g}):} Zero-writeback recurrence lowers teacher-forced $32$-token reference-block NLL by $+0.0275\;\text{nats}$ ($[+0.0226, +0.0320]$) across $128$ held-out $32\text{K}$ validation traces, within $+0.0010\;\text{nats}$ ($[-0.0002, +0.0022]$) of two-stream refresh. Deploying \emph{Gear~3} (a $1$-token $28$-layer refiner on self-generated causal boundaries at $M_{\text{last}} < 0.10$, ${\sim}2.2\%$ of row-cycles), we formulate a per-step cost ledger ($M = 0.0$ host-sync counterfactual and within-run homogeneous fit $1 - (1 - \hat{p}_B)^B$, $\le 0.23\;\text{pp}$ residual), cut observed $B = 32$ step latency by $3.95\,\text{ms/step}$ ($69.74 \to 65.79\,\text{ms}$, $+15.2\%$ decode \texttt{tok/s}) via graphed sub-batch compaction, and audit $265$ paired traces showing how early \texttt{<think>} divergence, $15/24$ zero-trigger graph-path drift, and budget timeouts ($13/16$ losses vs.\ $16$ wins) yield no statistically detectable aggregate holdout accuracy difference ($227$ vs.\ $226/318$, $p = 1.00$).
\end{enumerate}

\section{Background and Experimental Methodology}
\label{sec:background}

\subsection{Hybrid BD-GDN + GQA MoE and Relaxed Self-Speculation}
\label{sec:bg_clover}

\paragraph{Hybrid Backbone and Gated Delta Recurrence.}
We study \texttt{Clover-35B-A3B-Preview} \citep{clover2026}, a $40$-layer hybrid block-diffusion model organized into $10$ four-layer stages ($3\times\text{BD-GDN} + 1\times\text{GQA}$) with hidden size $D = 2048$, vocabulary $V = 248{,}320$, and $34.66\text{B}$ parameters (${\sim}3\text{B}$ active per token via top-$8$ routing over $256$ routed experts plus $1$ shared expert). Each of the $30$ BD-GDN layers ($\ell \notin \{3, 7, \dots, 39\}$) maintains a $3$-tap causal depthwise convolution buffer $C_t^{(\ell)}$ and a recurrent value-key state matrix $S_t^{(\ell)} \in \R^{H_v \times d_v \times d_k}$ ($d_k = 128$, $H_k d_k = 2048$, $H_v d_v = 4096$) updated via the gated delta rule \citep{yang2025gdn}:
\begin{equation}
    S_t = \alpha_t S_{t-1}\bigl(I_{d_k} - \beta_t \hat{k}_t \hat{k}_t^\top\bigr) + \beta_t v_t \hat{k}_t^\top, \qquad y_t = S_t \hat{q}_t,
    \label{eq:gdn_update}
\end{equation}
where unit-norm keys $\|\hat{k}_t\|_2 = 1$, queries $\hat{q}_t$, values $v_t$, and output gates $z_t$ project from a fused input layer, scalar decay $\alpha_t \in (0, 1)^{H_v}$ and write strength $\beta_t \in (0, 1)^{H_v}$ project from gating weights, and block-diffusion pretraining couples a clean causal stream with $32$-token noisy diffusion blocks \citep{arriola2025bd3lm}.

\paragraph{Two-Gear Relaxed Self-Speculation in SGLang.}
Given a committed prefix $y_{\le t}$, Official Clover SGLang \citep{zheng2024sglang} executes two static CUDA graphs per decoding cycle:
\begin{itemize}[leftmargin=1.25em,itemsep=1.0pt,topsep=1.5pt]
    \item \emph{Gear~1 ($16$-Token Block Drafter):} Proposes $K = 16$ candidate tokens $\hat{y}_{1:K}$ in one parallel forward pass.
    \item \emph{Gear~2 (``Pass-0,'' $17$-Token Causal Verifier):} Evaluates the $K + 1 = 17$ sequence positions $[y_t, \hat{y}_1, \dots, \hat{y}_K]$ in parallel, producing post-penalty log-probabilities $\log p^{(1)}_j(\cdot) = \log p^{(1)}(\cdot \mid y_{\le t}, \hat{y}_{1:j})$ for $j \in \{0, \dots, K\}$ (with $\hat{y}_{1:0} = \varnothing$).
\end{itemize}
Rather than enforcing lossless greedy matching ($\delta = 0$) \citep{leviathan2023speculative}, Clover tests draft candidates $j \in \{0, \dots, K-1\}$ within log-probability slack $\delta = 0.60$:
\begin{align}
    \mathcal{A}_{\delta, j} &\triangleq \mathbb{I}\Bigl[\hat{y}_{j+1} = \arg\max_v \log p^{(1)}_j(v) \nonumber\\[-1pt]
    &\qquad \lor\; \log p^{(1)}_j(\hat{y}_{j+1}) \ge \max_v \log p^{(1)}_j(v) - \delta\Bigr], \nonumber \\[-1pt]
    c &= \min\bigl(\{0 \le j < K : \mathcal{A}_{\delta, j} = 0\} \cup \{K\}\bigr),
    \label{eq:relaxed_accept}
\end{align}
emits one verifier-selected boundary token $y^\star_{c+1}$ at slot $r = c \in \{0, \dots, K\}$ (including bonus slot $r = K$ when all $K = 16$ candidates pass, committing $c + 1$ tokens/cycle; $\texttt{accL} \triangleq \E[c + 1]$), and rolls back GQA KV and GDN states past slot $c$ when $c < K$. Offline block-diffusion audits (Appendix~\ref{app:stage2}, Table~\ref{tab:foundational_diag}) motivate contiguous prefix commitment ($+13.33\;\text{pp}$ over non-contiguous commitment on $150$ items) and inter-pass feature portals (at matched depth $T = 2$, severing state transmission loses $10.0\%$--$19.4\%$ of Stock-to-$T{=}2$ NLL gain). All runs compare against Official Clover SGLang ($\delta = 0.60$, H200).

\subsection{Evaluation Partitions, Determinism, and Statistical Protocol}
\label{sec:methodology}

\paragraph{Development Set ($N = 295$, $7$ Suites) and Speed Benchmarks.}
All $21$ single-GPU full-dev evaluations ($17$ model/adapter configurations in Table~\ref{tab:app_full_waves} plus $4$ interior horizon cutoffs in Table~\ref{tab:horizon_curve}), draft contraction ($\gamma$), escalation thresholds ($M$), and cutoffs ($H$) were developed on $295$ items across seven suites (client concurrency $16$ per GPU, $B \le 16$; \emph{Terminal-Agent} container turns serialized): \emph{Terminal-Agent} ($30$ three-turn Linux tasks), \emph{BFCL-v4} ($50$ live/parallel tool calls \citep{patil2025bfcl}), \emph{IFBench} ($60$ prompts, $171$ constraints \citep{pyatkin2025ifbench}), \emph{ZebraLogic} ($40$ CSP puzzles \citep{lin2025zebralogic}), \emph{AA-LCR} ($25$ untrimmed $16.5\text{K}$--$32.2\text{K}$ document tasks \citep{artificialanalysis2025aalcr}), \emph{GPQA Diamond} ($60$ STEM items \citep{rein2023gpqa}), and \emph{AIME 2024/25} ($30$ math problems, $16{,}384$-token cap). Isolated-H200 speed tests cover natural-EOS \emph{Short-512} ($8$ coding prompts, $11{,}195$ mean prompt tokens, $675$ generated [$667$ post-prefill decode] tokens), forced \emph{Steady-512} ($4 \times 512 = 2{,}048$ tokens, \texttt{ignore\_eos=True}), and batched sweeps ($B \in \{1..32\}$, $2{,}048$ forced tokens/req).

\paragraph{Untouched Blind Holdout ($N = 318$, $5$ Suites).}
Freezing all weights, thresholds ($\gamma = 0.25$, $M = 0.10$), and routing rules, we evaluate once at client concurrency $16$ ($B \le 16$) on a disjoint $318$-item blind holdout: \emph{AIME-Holdout} ($30$), \emph{GPQA-Holdout} ($138$), \emph{ZebraLogic-Holdout} ($40$), \emph{BFCL-Holdout} ($50$), and \emph{IFBench-Holdout} ($60$ prompts, $120$ instructions), with zero ID or normalized prompt overlap against the $295$ dev items and $1{,}501$ training/pool rows ($289$ overlaps removed pre-rollout; Appendix~\ref{app:training_repro}).

\paragraph{Greedy Determinism vs.\ Batch-Composition Drift.}
Under fixed batching order ($1{\times}\text{H200}$), greedy serving ($T = 0.0$) is bit-deterministic across restarts: $K = 5$ holdout boots yield $0/318$ item flips and zero variance in \texttt{accL} or unclosed \texttt{<think>}, replicating \emph{wall-clock latency} ($\text{mean} \pm \text{SD}$). Changing batch composition ($2{\times}\text{H200}$ DP splitting or pool co-batching) induces minor BF16 TensorCore reduction shifts ($1$--$3$ items/suite on Stock-DP and Pool-2G; on \TRIDENTTwoG{} vs.\ \TRIDENTTwoG{}-DP, five single-turn dev suites matched $240/240$, while \emph{Terminal-Agent} [$4$] and $32\text{K}$ \emph{AA-LCR} [$2$] shifted $6/295$; the six non-Terminal suites total $265$ items).

\paragraph{Unified Statistical Protocol.}
Primary comparisons report \emph{Micro accuracy ($\%$)}, \emph{exact two-sided McNemar $p$-values}, and \emph{two-sided $10\text{K}$-resample suite-stratified paired bootstrap $95\%$ CIs} on Micro $\Delta$ (with Macro alongside, and Holm step-down across the $m = 9$ paired single-GPU ablations vs.\ \TRIDENTTwoG{} with archived item logs [Table~\ref{tab:horizon_curve}, Stock Draft, Double-DPO]; conservative bounds across $m = 16$ non-2G rows of Table~\ref{tab:app_full_waves} [$p_{\text{adj}} \ge 0.57$] or all $m = 20$ non-2G single-GPU dev runs [$p_{\text{adj}} \ge \min(1, 20 \times 0.0357) = 0.71$] are likewise non-significant). On $N = 318$ holdout items ($d = 43$ discordant pairs, $\text{SE} \approx 2.06\;\text{pp}$), two-sided MDE at $80\%$ power ($\alpha = 0.05$) is ${\sim}5.8\;\text{pp}$.

\section{Co-Aligned Self-Speculation and the Workload-Regime Gap (\TRIDENTTwoG{})}
\label{sec:trident_2g}

\subsection{The Speculative Workload-Regime Decomposition}
\label{sec:workload_regimes}

\begin{table}[t]
\centering
\footnotesize
\renewcommand{\arraystretch}{0.93}
\setlength{\tabcolsep}{2.8pt}
\caption{Speculative serving regimes comparing Official Clover SGLang Stock vs.\ \TRIDENTTwoG{} ($\delta = 0.60$, NVIDIA H200). Forced \texttt{ignore\_eos} microbenchmarks inflate step-level speedups; real wall-clock savings come from shorter trajectories and fewer unclosed \texttt{<think>} timeouts.}
\label{tab:workload_regimes}
\resizebox{\columnwidth}{!}{%
\begin{tabular}{@{}llrrr@{}}
\toprule
\textbf{Execution Regime} & \textbf{Metric} & \textbf{Stock} & \textbf{\TRIDENTTwoG{}} & \textbf{Shift} \\
\midrule
1. Forced Stress ($B{=}1$) & Steady-512 \texttt{tok/s} & $688.4$ & $\mathbf{824.3}$ & $+19.7\%$ \\
\quad (\texttt{ignore\_eos}, $4{\times}2048$) & Committed tok/cyc (\texttt{accL}) & $9.02$ & $\mathbf{10.78}$ & $+19.5\%$ \\
\midrule
2. Short Natural-EOS ($B{=}1$) & Short-512 \texttt{tok/s} & $442.3$ & $450.6$ & $+1.9\%$ \\
\quad ($8$ prompts, $675$ tok) & E2E latency (\texttt{s}) & $3.667$ & $3.599$ & $-1.9\%$ \\
\midrule
3. Real Reasoning Traces & Holdout \texttt{accL} ($N{=}318$) & $6.41$ & $6.38$ & $-0.5\%$ \\
\quad ($1.26\text{M}\to 1.21\text{M}$ tok, & Holdout Unclosed \texttt{<think>} & $78$ & $\mathbf{63}$ & $-19.2\%$ \\
\quad client conc.\ $16$, $B\le 16$) & Holdout $K{=}5$ Wall (\texttt{s}) & $568.0{\pm}7.1$ & $\mathbf{543.9{\pm}6.8}$ & $\mathbf{-4.2\%}$ \\
& Dev $1{\times}\text{H200}$ Wall (\texttt{s}) & $609.9$ & $\mathbf{560.0}$ & $-8.2\%$ \\
& Dev $2{\times}\text{H200}$ DP Wall (\texttt{s}) & $309.0$ & $\mathbf{285.4}$ & $\mathbf{-7.6\%}$ \\
\midrule
4. Batched Convergence & $B{=}16$ step (\texttt{ms}) / \texttt{tok/s} & $44.11$ / $3513$ & $45.08$ / $3498$ & $+2.2\%$ / $-0.4\%$ \\
\quad ($2048$ forced tok/req) & $B{=}32$ step (\texttt{ms}) / \texttt{tok/s} & $63.58$ / $5118$ & $64.20$ / $4404$ & $+0.97\%$ / $-14.0\%$ \\
\bottomrule
\end{tabular}%
}
\end{table}

Speculative decoding studies often headline single-stream forced-length throughput (\texttt{ignore\_eos=True}). Profiling \TRIDENTTwoG{} vs.\ Stock across four regimes (Table~\ref{tab:workload_regimes}) shows why forced microbenchmarks fail to predict reasoning makespan:
\begin{enumerate}[leftmargin=1.35em,itemsep=0.8pt,topsep=1.2pt]
    \item \emph{Forced-Decode Stress (\emph{Steady-512}, $B = 1$, \texttt{ignore\_eos=True}):} Sustaining $2{,}048$ tokens across $4$ prompts lifts committed tokens/cycle ($\texttt{accL} = \E[c + 1]$) from $9.02$ to $10.78$ and decode speed by $+19.7\%$ ($688.4 \to 824.3\,\text{tok/s}$). Because \texttt{ignore\_eos=True} runs past natural EOS into repetitive text, even frozen-verifier perturbations hit $821.5$--$822.8\,\text{tok/s}$ (\texttt{accL} $11.57$--$11.70$; Table~\ref{tab:app_full_waves}) without improving natural-EOS speed or suite wall time.
    \item \emph{Short Natural-EOS (\emph{Short-512}, $B = 1$):} Across $8$ coding prompts ($675$ generated [$667$ post-prefill decode] tokens over $106$ cycles), decode moves $+1.9\%$ ($442.3 \to 450.6\,\text{tok/s}$, \texttt{accL} $6.37$), within single-prompt variance.
    \item \emph{Free-Running Reasoning ($1.2\text{M}{+}$ Tokens, Concurrency $16$):} Across $318$ holdout items ($B \le 16$) and $295$ dev items, \emph{committed tokens/cycle and effective aggregate throughput are invariant}: Holdout \texttt{accL} is $6.41$ on Stock ($1{,}258{,}698$ tokens / $196{,}332$ cumulative per-request cycles; $2{,}216\,\text{tok/s}$ over $568.0\,\text{s}$) vs.\ $6.38$ on \TRIDENTTwoG{} ($1{,}205{,}850 / 189{,}084$; $2{,}217\,\text{tok/s}$ over $543.9\,\text{s}$, $+0.05\%$ effective \texttt{tok/s} delta; Dev \texttt{accL} $6.47$ vs.\ $6.31$). By Little's Law at concurrency $16$ (mean active batch $\bar{B} \approx 12$--$14$ across bulk drain and tail items), $189{,}084$ row-cycles equal ${\sim}14{,}000$--$15{,}500$ batched GPU verification steps at ${\sim}35$--$39\,\text{ms/step}$ (with chunked prefill), matching Table~\ref{tab:batch_scaling}'s $30.1$--$45.1\,\text{ms/step}$ for $B \in [8, 16]$. Wall-time cuts---$-4.2\%$ across $5/5$ holdout boots (\HoldoutKFiveStockWall{} $\to$ \HoldoutKFiveTwoGWall{}), $-8.2\%$ on $1{\times}\text{H200}$ Dev ($609.9 \to 560.0\,\text{s}$), and $-7.6\%$ on $2{\times}\text{H200}$ DP ($309.0 \to 285.4\,\text{s}$)---thus track $-4.2\%$ fewer tokens and $19\%$--$28\%$ fewer unclosed \texttt{<think>} timeouts ($78 \to 63$ holdout, $46 \to 36$ dev, $47 \to 34$ DP).
    \item \emph{Batched Step-Latency Convergence ($B = 1..32$):} In-place verifier merging keeps full-$B$ step latency within $<1\%$ of Stock at $B = 32$ ($64.20$ vs.\ $63.58\,\text{ms/step}$, $+0.97\%$; Table~\ref{tab:batch_scaling}), while speculative \texttt{tok/s} gains vanish under step-latency convergence at $B \ge 16$ ($3{,}497.5$ vs.\ $3{,}513.3\,\text{tok/s}$ at $B = 16$; $-14.0\%$ at $B = 32$ under post-EOS trajectory variance).
\end{enumerate}

\begin{figure*}[t]
    \centering
    \includegraphics[width=0.77\textwidth]{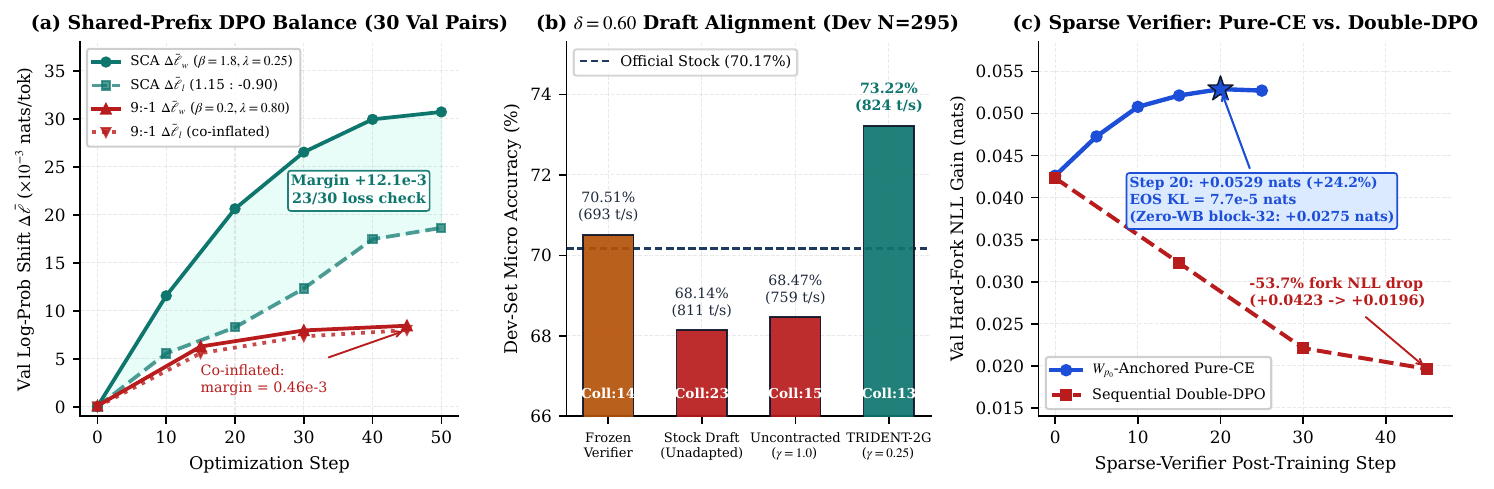}
    \caption{Post-training dynamics for \TRIDENTTwoG{} (\S\ref{sec:sca}--\S\ref{sec:contraction}) and \TRIDENTThreeG{} (\S\ref{sec:gear3_design}). (a) On $30$ held-out contrastive fork pairs (loss check), standard per-token anchored DPO ($\beta = 0.20, \lambda_{\text{anc}} = 0.80$, $9 : -1$ initial gradient ratio) co-inflates rejected loops ($\mathcal{L}_{\text{pref,val}} \approx \ln 2$), whereas rebalanced SCA ($\beta = 1.80, \lambda_{\text{anc}} = 0.25$, $1.15 : -0.90$) separates chosen from rejected log-likelihoods. (b) Development observations under $\delta = 0.60$: adapting only Gear~1 against frozen Stock Gear~2 yields no accuracy or wall-time gain ($70.51\%$, $693\,\text{tok/s}$), whereas co-aligning Gear~2 with contracted Gear~1 ($\gamma = 0.25$) preserves $13/265$ collision hygiene at $824.3\,\text{tok/s}$ steady decode. (c) For Gear~3, sequential Double-DPO degrades held-out hard-fork NLL gain by $-53.7\%$, whereas verifier-anchored Pure-CE raises fork NLL gain by $+24.2\%$ ($\KL_{\text{EOS}} = 7.7 \times 10^{-5}\;\text{nats}$) and lowers zero-writeback $32$-token draft-block NLL by $+0.0275\;\text{nats}$.}
    \label{fig:sca_dynamics}
\end{figure*}

\subsection{Verifier Slack-Set Constraint and Speculation-Consistent Alignment}
\label{sec:sca}

\paragraph{Local Conditional $\delta$-Slack Set vs.\ Drafter-Only Adaptation.}
Under Eq.~\eqref{eq:relaxed_accept}, a frozen Gear~2 verifier $p^{(1)}$ restricts every accepted draft token at prefix $h = (y_{\le t}, \hat{y}_{1:j})$ to its \emph{local conditional $\delta$-slack set} $\{\hat{y} : \log p^{(1)}(\hat{y} \mid h) \ge \max_v \log p^{(1)}(v \mid h) - \delta\}$ (probability ratio $\ge e^{-0.60} \approx 0.549$). While re-ordering near-tied candidates inside that set can still branch downstream prefixes, our tested drafter-only adaptation against frozen Stock Gear~2 (\emph{Frozen-Verifier Draft}, Table~\ref{tab:dev_ablations}) yielded no dev accuracy or wall-time gain ($208$ vs.\ $207/295$, $630.1$ vs.\ $609.9\,\text{s}$, $413.4$ vs.\ $442.3\,\text{tok/s}$ Short-512, $692.7$ vs.\ $688.4\,\text{tok/s}$ Steady-512), motivating direct verifier alignment.

\paragraph{Shared-Prefix Loop Co-Inflation and Rebalanced \textsc{SCA}.}
To curb runaway \texttt{<think>} loops in Gear~2, we curate $292$ decontaminated on-policy SGLang preference pairs ($262$ train, $30$ loss-check val; Appendix~\ref{app:training_repro}): chosen traces $y_w$ finish concisely (median $2{,}839$ tokens), whereas rejected traces $y_l$ share long initial \texttt{<think>} prefixes before entering repetitive spirals (median $3{,}788$ tokens, $21.9\%$ unclosed \texttt{<think>}). Let $\bar{\ell}_\theta(y \mid x) = \frac{1}{|y|}\sum_{t=1}^{|y|}\log \pi_\theta(y_t \mid x, y_{<t})$ (${\sim}-0.25\;\text{nats/tok}$) and $\Delta\bar{\ell}_y \triangleq \bar{\ell}_\theta(y \mid x) - \bar{\ell}_{\text{ref}}(y \mid x)$. Under anchored length-normalized preference optimization \citep{rafailov2023dpo,meng2024simpo},
\begin{equation}
    \mathcal{L}_{\text{SCA}}(\theta) = -\log \sigma\!\Bigl(\beta\bigl(\Delta \bar{\ell}_w - \Delta \bar{\ell}_l\bigr)\Bigr) - \lambda_{\text{anc}}\,\bar{\ell}_\theta(y_w \mid x),
    \label{eq:sca_loss}
\end{equation}
writing $g_w = \nabla_\theta \bar{\ell}_w$ and $g_l = \nabla_\theta \bar{\ell}_l$, at $\theta = \theta_{\text{ref}}$ ($\sigma(0) = \tfrac{1}{2}$) we have $-\nabla_\theta \mathcal{L}_{\text{SCA}} = (\tfrac{\beta}{2} + \lambda_{\text{anc}})g_w - \tfrac{\beta}{2}g_l$, so a first-order step co-inflates rejected likelihood ($\Delta\bar{\ell}_l > 0$) whenever $\langle g_l, g_w \rangle / \|g_l\|_2^2 > (\beta/2)/(\beta/2 + \lambda_{\text{anc}})$. Sum-DPO weights $(\beta = 0.20, \lambda_{\text{anc}} = 0.80)$ give a $9 : -1$ ratio (threshold $0.10/0.90 = 1/9$): on the $30$-pair check, rejected spirals rise with chosen traces ($\Delta\bar{\ell}_w = +0.00844$, $\Delta\bar{\ell}_l = +0.00798$, held-out preference loss component $\mathcal{L}_{\text{pref,val}} \triangleq -\log\sigma(\beta(\Delta\bar{\ell}_w - \Delta\bar{\ell}_l)) = 0.6931 \approx \ln 2$, excluding the anchor offset; Figure~\ref{fig:sca_dynamics}a). Rebalancing to \textsc{SCA} ($\beta = 1.80, \lambda_{\text{anc}} = 0.25$, ratio $1.15 : -0.90$, threshold $0.90/1.15 \approx 0.78$) expands held-out margin $26.3\times$ to $+0.01208$ ($23/30$ pairs) at EOS/boilerplate KL of $6.5 \times 10^{-5}$ and $7.4 \times 10^{-4}\;\text{nats}$.

\paragraph{Zero-Overhead In-Place FP32 Tangent Merge.}
Because SGLang captures fused projections (\texttt{qkv\_proj}, \texttt{in\_proj\_qkvz}, \texttt{gate\_up\_proj}) inside static CUDA graphs where dynamic LoRA branches \citep{hu2022lora} add launch latency, we train $\Delta W_{p_0}$ across Core layers $L_{12..27}$ ($r = 32$; $r = 64$ on shared experts) and Coda layers $L_{31,35,39}$ ($r = 16$), accumulate it in FP32 onto base tensors at startup, and rebuild fused GDN projections:
\begin{equation}
    W_{\text{verify}}^{(1)} \leftarrow \operatorname{BF16}\!\Bigl(\operatorname{FP32}(W_{\text{stock}}) + \Delta W_{p_0}^{\text{FP32}}\Bigr).
    \label{eq:w_verify1}
\end{equation}
This merge adds $0.00\,\text{GiB}$ of runtime HBM and zero extra kernels during Gear~2 verification.

\subsection{Co-Distilled Block-Drafter Contraction (\texorpdfstring{$\gamma = 0.25$}{gamma = 0.25})}
\label{sec:contraction}

Under $\delta = 0.60$ slack, Gear~1 must also track the aligned verifier distribution. We co-distill a rank-$16$ drafter residual $\Delta W_d$ on Core layers $L_{12..27}$ against frozen $W_{\text{verify}}^{(1)}$ across $469$ decontaminated $32\text{K}$-cap traces using prefix-weighted block-diffusion KL divergence \citep{loopd2026}, and pre-compose Gear~1 weights in FP32 with an interior contraction factor $\gamma \in [0, 1]$:
\begin{equation}
    W_{\text{draft}}(\gamma) = \operatorname{BF16}\!\Bigl(W_{\text{stock}}^{\text{FP32}} + \Delta W_{p_0}^{\text{FP32}}\big|_{L_{12..27}} + \gamma\,\Delta W_d^{\text{FP32}}\Bigr),
    \label{eq:w_draft}
\end{equation}
materializing only the $64$ adapted Core tensors ($+1.05\,\text{GiB}$ BF16 on H200; unadapted layers alias $W_{\text{verify}}^{(1)}$ pointers).

In dev diagnostics (Figure~\ref{fig:sca_dynamics}b, Table~\ref{tab:dev_ablations}), keeping unadapted stock Gear~1 with an earlier Step-$30$ \textsc{SCA} verifier (\emph{Stock Draft}) raised $2$-gram stutters $+77\%$ ($13 \to 23/265$) and scored $201/295$ (raw McNemar $p = \AblPStockDraft{}$ vs.\ \TRIDENTTwoG{}, $m = 9$ Holm $p = \AblPStockDraftHolm{}$), while uncontracted $\gamma = 1.0$ on Step-$50$ scored $202/295$ ($15$ stutters; $759.1$ vs.\ $824.3\,\text{tok/s}$ Steady-512; $420.3$ vs.\ $450.6\,\text{tok/s}$ Short-512). Because \emph{Stock Draft} used Step-$30$ and pure $\gamma = 0$ on Step-$50$ ran only speed microbenchmarks, we treat these dev runs as observational motivation for freezing $\gamma = 0.25$ ($13/265$ collision parity, $824.3\,\text{tok/s}$) before holdout testing.

\section{Conditional Depth Recurrence in Speculative Engines (\TRIDENTThreeG{})}
\label{sec:trident_3g}

\begin{figure*}[t]
    \centering
    \includegraphics[width=0.77\textwidth]{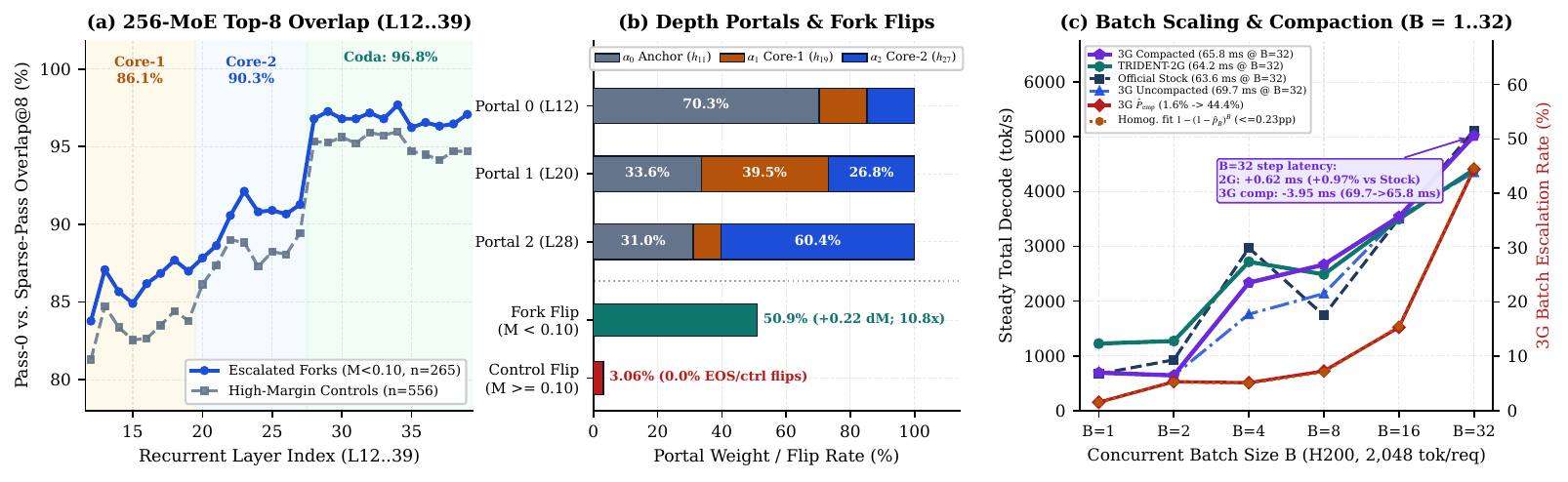}
    \caption{White-box profiling of \TRIDENTThreeG{} ($821$ H200 boundary events across $35$ stratified dev items, \S\ref{sec:gear3_design}) and $2{,}048$-token batched scaling ($B \in \{1..32\}$, \S\ref{sec:cost_ledger}). (a) Pass-0 vs.\ Pass-1 top-$8$ routing overlap across $256$ experts rises from $86.1\%$ ($L_{12..19}$) to $90.3\%$ ($L_{20..27}$) and $96.8\%$ ($L_{28..39}$), averaging $91.9\%$. (b) Depthwise portal weights shift from $70.3\%$ prelude anchor at $L_{12}$ to $66.4\%$--$69.0\%$ recurrent mass at $L_{20,28}$; greedy flips reach $50.9\%$ on gated low-margin forks ($M < 0.10$) vs.\ $3.06\%$ on $M \ge 0.10$ controls ($0.0\%$ EOS/control flips). (c) Across $B = 1..32$, empirical batch escalation closely follows the within-run homogeneous-independence fit $1 - (1 - \hat{p}_B)^B$ ($\le 0.23\;\text{pp}$ residual); at $B = 32$, graphed sparse sub-batch compaction reduces observed step latency by $3.95\,\text{ms/step}$ ($69.74 \to 65.79\,\text{ms}$; excess over \TRIDENTTwoG{} $+5.54 \to +1.59\,\text{ms/step}$, $+15.2\%$ decode \texttt{tok/s}).}
    \label{fig:whitebox_batch}
\end{figure*}

We next extend \TRIDENTTwoG{} with \emph{Gear~3} (``Pass-1,'' a $1$-token $28$-layer \emph{Sparse Recurrent Refiner}, forming \TRIDENTThreeG{}) to examine how teacher-forced block NLL gains relate to live $1$-token causal boundary refinement---which yields no statistically detectable aggregate holdout accuracy difference---and what conditional recurrence costs in an overlap-scheduled batched engine.

\subsection{Zero-Mutation 3-Graph Engine and Teacher-Forced Block Efficacy}
\label{sec:gear3_design}

\paragraph{Read-Only GDN and Isolated GQA 1-Token Graph.}
Because Eq.~\eqref{eq:relaxed_accept} commits prefix $\hat{y}_{1:c}$, refinement targets only boundary slot $r = c \in \{0, \dots, K\}$ (the first rejected slot when $c < K$, or bonus slot $r = K$ when all $16$ candidates pass, where Gear~3 also applies its margin gate). After 2D slot-local repetition penalties at slot $r$, a two-stage $256 \times 970$ BF16 \texttt{topk(2)} kernel ($50.7\,\mu\text{s}$) computes Pass-0 top-$2$ margin $M_{\text{last}} = z^{(1)}_{(1)} - z^{(1)}_{(2)}$. Whenever $M_{\text{last}} < M$ ($M = 0.10$, ${\sim}2.2\%$ of row-cycles), a $25\,\mu\text{s}$ staging graph gathers the $3$-tap pre-verify conv slice at slot $r$, and Gear~3 replays $L_{12..39}$ ($28$ layers, $+1.22\,\text{GiB}$ BF16 weights $W_{\text{verify}}^{(2)} = \operatorname{BF16}(\operatorname{FP32}(W_{\text{stock}}) + \Delta W_{p_0}^{\text{FP32}} + \Delta W_{v_2}^{\text{FP32}})$) as a $1$-token CUDA graph (${\sim}800\,\mu\text{s}$). Three depthwise softmax portals at $\ell \in \{12, 20, 28\}$ blend normalized Pass-0 outputs $\widehat{v}_s = \operatorname{RMSNorm}(v_s)$ for $\mathcal{P} = [h^{(1)}_{11}, h^{(1)}_{19}, h^{(1)}_{27}]$ ($b_0 = 1.0$):
\begin{align}
    \alpha_s &= \operatorname{softmax}_s\!\left(\frac{q_c^\top \widehat{v}_s + q_\ell^\top k_{\ell, s}}{\sqrt{D}} + b_0 \mathbb{I}[s=0]\right), \nonumber \\[-1pt]
    h_{\text{mix}} &= \alpha_0 v_0 + \sum_{s=1}^{2} \alpha_s \, v_s \frac{\operatorname{RMS}(v_0)}{\operatorname{RMS}(v_s)}.
    \label{eq:loopres}
\end{align}
To prevent speculative state corruption without cloning caches, BD-GDN layers inside Gear~3 execute a read-only query $y^{(2)}_r = S^{(1)}_r \hat{q}^{(2)}_r$ ($0\%$ mutation to convolution buffers or $S^{(1)}_r$), while GQA layers $\ell \in \{15, \dots, 39\}$ run on a private non-mutating FlashInfer backend ($0\%$ KV writeback). We train $\Delta W_{v_2}$ and the portals atop frozen $W_{\text{verify}}^{(1)}$ via verifier-anchored cross-entropy (\emph{Pure-CE}):
\begin{align}
    \mathcal{L}_{\text{Gear3}} &= \mathcal{L}_{\text{CE}}^{\text{clean+fork+noisy}} + \lambda_{\text{eos}}\,\KL\!\bigl(p_{W_{p_0}}^{\text{EOS}} \,\big\|\, p_{\text{Gear3}}^{\text{EOS}}\bigr) \nonumber \\[-1pt]
    &\quad + \lambda_{\text{boil}}\,\KL\!\bigl(p_{W_{p_0}}^{\mathcal{B}} \,\big\|\, p_{\text{Gear3}}^{\mathcal{B}}\bigr) + \lambda_{\text{int}}\,\mathcal{R}_{\text{int-eos}},
    \label{eq:pure_ce_gear3}
\end{align}
($\lambda_{\text{eos}} = \lambda_{\text{boil}} = 1.0, \lambda_{\text{int}} = 0.50$, selected at Step~$20$). Unlike sequential Double-DPO---which degrades held-out hard-fork NLL gain ($45{,}621$ fork tokens across $128$ traces) by $-53.7\%$ ($+0.0423 \to +0.0196\;\text{nats}$, $203/295$ dev; Figure~\ref{fig:sca_dynamics}c)---\emph{Pure-CE} raises validation hard-fork NLL gain by $+24.2\%$ ($+0.0426 \to +0.0529\;\text{nats}$) at $\KL_{\text{EOS}} = 7.7 \times 10^{-5}\;\text{nats}$.

\begin{table}[t]
\centering
\footnotesize
\renewcommand{\arraystretch}{0.93}
\setlength{\tabcolsep}{2.7pt}
\caption{Teacher-forced $32$-token draft-block recurrence audit across $128$ held-out $32\text{K}$ validation traces (also used to monitor training loss gates / Step-$20$ selection; $33{,}470$ masked positions across $1{,}947$ block clusters). Block-cluster bootstrap $95\%$ CIs measure NLL gain $\Delta = \text{NLL}_{\text{Pass-0}} - \text{NLL}_{\text{arm}}$ (positive is better). Zero-writeback freezes committed Pass-0 caches, matching two-stream refresh within $+0.0010\;\text{nats}$ ($95\%$ CI $[-0.0002, +0.0022]$).}
\label{tab:block_recurrence_audit}
\resizebox{\columnwidth}{!}{%
\begin{tabular}{@{}lrrr@{}}
\toprule
\textbf{Readout Configuration (Block-32)} & \textbf{NLL} & \textbf{$\Delta$ NLL [95\% CI]} & \textbf{w$\to$r / r$\to$w} \\
\midrule
Pass-0 Baseline (Gear~2 $W_{\text{verify}}^{(1)}$) & $1.6492$ & Reference & --- \\
Single-Pass Drafter LoRA ($T{=}1$) & $1.6568$ & $-0.0076$ $[-0.0225, +0.0060]$ & $796 / 689$ \\
\midrule
\multicolumn{4}{@{}l}{\emph{Deployed Step-20 Pure-CE Recurrent Adapter (\TRIDENTThreeG{}):}} \\
\quad Two-Stream Loop (Full Writeback) & $1.6207$ & $+0.0285$ $[+0.0235, +0.0336]$ & $457 / 270$ \\
\quad Block-Only Loop (Zero Writeback) & $1.6217$ & $+0.0275$ $[+0.0226, +0.0320]$ & $433 / 278$ \\
\midrule
\multicolumn{4}{@{}l}{\emph{Unconstrained 150-Step Capacity Follow-Up Ablations:}} \\
\quad Higher-LR Loop (Two-Stream) & $1.6147$ & $+0.0345$ $[+0.0283, +0.0416]$ & $559 / 336$ \\
\quad Higher-LR Loop (Zero Writeback) & $1.6139$ & $+0.0353$ $[+0.0287, +0.0420]$ & $566 / 327$ \\
\quad $4\times$ LoRA Rank Expansion (Overfit) & $1.6831$ & $-0.0339$ $[-0.0431, -0.0251]$ & $676 / 886$ \\
\bottomrule
\end{tabular}%
}
\end{table}

\paragraph{Teacher-Forced Draft-Block Efficacy vs.\ Live 1-Token Scope.}
We first evaluate teacher-forced $32$- and $16$-token masked draft blocks across $128$ held-out $32\text{K}$ validation traces ($33{,}470$ positions in $1{,}947$ block-$32$ clusters; $33{,}569$ in $3{,}893$ block-$16$ clusters; because these $128$ traces also monitored training loss gates, CIs reflect fixed-checkpoint block-cluster resampling; Table~\ref{tab:block_recurrence_audit}):
\begin{enumerate}[leftmargin=1.35em,itemsep=0.8pt,topsep=1.2pt]
    \item \emph{Zero-Writeback Block Gain and Cache-Freeze Parity:} Looping the uncommitted $32$-token block against frozen Pass-0 caches lowers NLL from $1.6492$ to $1.6217\;\text{nats}$ ($\Delta = +0.0275$, $95\%$ CI $[+0.0226, +0.0320]$, $433$ w$\to$r vs.\ $278$ r$\to$w flips, net $+0.46\%$; $+0.0231$ $[+0.0199, +0.0262]$ on block-$16$), whereas single-pass $T = 1$ LoRA gives $-0.0076$. Two-stream writeback reaches $1.6207\;\text{nats}$ ($\Delta = +0.0285$ $[+0.0235, +0.0336]$, $457 / 270$ flips), a $+0.0010\;\text{nat}$ gap ($[-0.0002, +0.0022]$ block-$32$; $+0.0002$ $[-0.0007, +0.0012]$ block-$16$).
    \item \emph{High-Entropy Concentration and Capacity Limits:} Gains concentrate on high-entropy tokens ($H > 1.0\;\text{nat}$, $n = 15{,}312$: $+0.0544\;\text{nats}$ $[+0.0439, +0.0641]$; two-stream $+0.0566$) vs.\ boilerplate ($H < 0.3\;\text{nat}$, $n = 14{,}923$: $+0.0013$, $0$ flips). Under $150$-step ablations, higher LR reaches $+0.0353\;\text{nats}$ $[+0.0287, +0.0420]$ zero-writeback ($+0.0313$ block-$16$), while $4\times$ rank overfits ($-0.0339\;\text{nats}$).
\end{enumerate}

\paragraph{Live H200 White-Box Profiling and Unmeasured 1-Token Bridge.}
Across $821$ live H200 boundary events on $35$ dev items ($265$ gated forks at $M_{\text{last}} < 0.10$ and $556$ shadow controls at $M_{\text{last}} \ge 0.10$; Figure~\ref{fig:whitebox_batch}a--b), Gear~3 flips Pass-0's greedy token on $135/265 = \WhiteboxFlipPct{}$ of gated forks (top-$2$ margin $10.8\times$, $0.0223 \to 0.2403$) vs.\ $17/556 = \WhiteboxCtrlFlipPct{}$ of controls, with $0/135$ ($\WhiteboxCtrlPct{}$) altering \texttt{</think>} or EOS/control tokens (lexical [$\WhiteboxLexicalPct{}$], syntax [$\WhiteboxStructPct{}$], discourse [$\WhiteboxDiscoursePct{}$], math/code [$\WhiteboxMathCodePct{}$]) and $91.9\%$ mean top-$8$ expert overlap ($86.1\%$, $90.3\%$, $96.8\%$ across $L_{12..19,20..27,28..39}$). Crucially, Table~\ref{tab:block_recurrence_audit} audits $32/16$-token masked reference blocks, whereas live Gear~3 executes $1$-token causal boundary refinement on self-generated prefixes; whether live gated $1$-token flips improve local NLL on self-generated states remains an unmeasured bridge (\S\ref{sec:limitations}).

\subsection{Quantitative Serving Cost Ledger and Sub-Batch Compaction}
\label{sec:cost_ledger}

\begin{table}[t]
\centering
\footnotesize
\renewcommand{\arraystretch}{0.92}
\setlength{\tabcolsep}{3.0pt}
\caption{Additive first-order single-stream ($B = 1$) H200 per-cycle latency decomposition pairing $500$-replay isolated kernel microbenchmarks with matched-trajectory live counterfactuals on Short-512 ($675$ generated tokens [$667$ post-prefill decode tokens] / $106$ cycles). Isolated GPU kernels sum to $15.5\%$ ($+105.5\,\mu\text{s}$), the live $M = 0.0$ \texttt{.item()} counterfactual adds $52.7\%$ ($+358.5\,\mu\text{s}$), and $31.8\%$ ($+216.0\,\mu\text{s}$) is the remaining 3-graph capture/dispatch residual.}
\label{tab:microbench}
\resizebox{\columnwidth}{!}{%
\begin{tabular}{@{}llrr@{}}
\toprule
\textbf{Component} & \textbf{Execution Mechanism} & \textbf{Latency} & \textbf{Net $\Delta$/cyc} \\
\midrule
Stock Boundary Stub & Zero-sync Pass-0 boundary accept & $18.8\,\mu\text{s}$ & Baseline \\
Naive Margin Gate & $1$-CTA $[B, V]$ FP32 cast + \texttt{topk(2)} & $72.5\,\mu\text{s}$ & $(+53.7\,\mu\text{s})$ \\
Two-Stage BF16 Gate & $256{\times}970$ BF16 \texttt{NaN}-safe \texttt{topk(2)} & $50.7\,\mu\text{s}$ & $+31.9\,\mu\text{s}$ \\
Pass-0 Feature Copy & $27$-kernel static \texttt{.copy\_()} (conv + portals) & $50.5\,\mu\text{s}$ & $+50.5\,\mu\text{s}$ \\
1-Token Staging Graph & Static gather CUDA graph ($2.8\%$ cycles) & $25.0\,\mu\text{s}$ & $+0.7\,\mu\text{s}$ \\
1-Token 28L Replay & Amortized over $3/107$ ($2.8\%$) cycles & ${\sim}800\,\mu\text{s}$ & $+22.4\,\mu\text{s}$ \\
\midrule
Total Active GPU Work & Sum of isolated GPU kernels ($15.5\%$) & --- & $+105.5\,\mu\text{s}$ \\
\midrule
Live $M{=}0.0$ Sync Test & $0$ \texttt{topk(2)}, $0$ Gear~3, $1$ \texttt{.item()} ($\ZeroTrigDecTps{}\,\text{t/s}$) & $\ZeroTrigMsPerCyc{}$ & $\ZeroTrigDeltaUs{}$ \\
Total Non-Kernel Residual & $M{=}0.0$ sync ($52.7\%$) + 3-graph residual ($31.8\%$) & --- & $+574.5\,\mu\text{s}$ \\
\midrule
Observed 3G vs.\ 2G $\Delta$ & $14.64\,\text{ms/cyc}$ ($427.6\,\text{t/s}$) vs.\ $13.96\,\text{ms/cyc}$ ($450.6\,\text{t/s}$) & --- & $+680.0\,\mu\text{s}$ \\
\bottomrule
\end{tabular}%
}
\end{table}

Low per-row-cycle trigger rates ($p \approx 2.2\%$ of verification cycles, ${\sim}0.35\%$ of generated tokens) create the illusion that conditional depth recurrence is nearly free. In an overlap-scheduled, continuously batched speculative engine, however, expected per-step latency $\E[T_{3\text{G}}(B)]$ at batch size $B$ follows:
\begin{align}
    \E[T_{3\text{G}}(B)] &= T_{2\text{G}}(B) + c_{\text{fixed}}(B) + s_{\text{sync}}(B)\,\mathbb{I}_{\text{host}} \nonumber \\[-1pt]
    &\quad + \sum_{k=1}^{B}\Pr(K_{\text{esc}} = k \mid B)\,C_{\text{esc}}(B, k),
    \label{eq:cost_ledger}
\end{align}
where $T_{2\text{G}}(B)$ is two-gear verification step latency, $c_{\text{fixed}}(B)$ is per-step non-escalated 3G GPU work executed on every cycle ($+82.4\,\mu\text{s}$ at $B = 1$ for the BF16 margin gate and Pass-0 feature copy), $s_{\text{sync}}(B)$ is the host-synchronization and multi-graph dispatch overhead incurred when Python control flow inspects a device predicate ($\mathbb{I}_{\text{host}} \in \{0, 1\}$), and $C_{\text{esc}}(B, k)$ is the conditional replay cost when $K_{\text{esc}} = k \in \{1, \dots, B\}$ rows escalate ($P_{\text{batch}}(B) \triangleq \Pr(K_{\text{esc}} \ge 1 \mid B)$). Writing $\bar{C}_{\text{esc}}(B) \triangleq \E[C_{\text{esc}}(B, K_{\text{esc}}) \mid K_{\text{esc}} \ge 1]$, step throughput $\text{TPS}(B) = B \cdot a(B) / \E[T_{3\text{G}}(B)]$ for committed tokens/cycle $a(B)$ breaks even only if $\Delta a(B) / a(B) > [c_{\text{fixed}}(B) + s_{\text{sync}}(B)\,\mathbb{I}_{\text{host}} + P_{\text{batch}}(B)\,\bar{C}_{\text{esc}}(B)] / T_{2\text{G}}(B)$.

\begin{figure*}[t]
    \centering
    \includegraphics[width=0.77\textwidth]{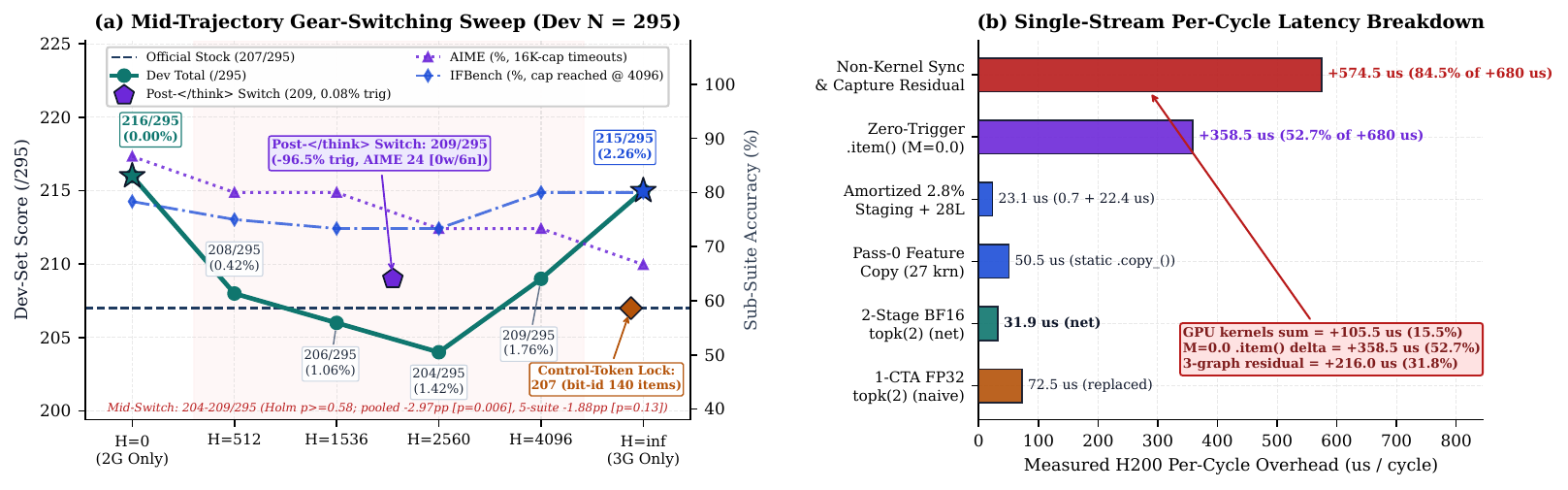}
    \caption{Development-set mid-trajectory gear-switching sweep and single-stream latency breakdown. (a) Five intra-request switching schedules---fixed cutoffs $H \in \{512, 1536, 2560, 4096\}$ and Post-\texttt{</think>} Switch ($209/295$, $-96.5\%$ triggers)---score $204$--$209/295$ vs.\ $215$--$216/295$ for homogeneous \TRIDENTTwoG{}/\TRIDENTThreeG{} (pairwise Holm-adjusted $p \ge 0.58$ vs.\ 2G and $\ge 0.59$ vs.\ 3G; exploratory post-hoc pooled per-item interior contrast $-2.97\;\text{pp}$, $p = 0.0064$, or $-1.88\;\text{pp}$, $p = 0.13$ excluding \emph{Terminal} and \emph{AA-LCR}). (b) Additive first-order single-stream H200 split: isolated GPU kernels sum to $+105.5\,\mu\text{s/cycle}$ ($15.5\%$), the live $M = 0.0$ counterfactual adds $+358.5\,\mu\text{s}$ ($52.7\%$; $97.7\%$ of raw Steady-512 \texttt{tok/s} drop; ${\sim}70\%$ of cycle-time delta), and $+216.0\,\mu\text{s}$ ($31.8\%$) is the 3-graph capture/dispatch residual ($+574.5\,\mu\text{s}$ [$84.5\%$] non-kernel).}
    \label{fig:horizon_microbench}
\end{figure*}

\paragraph{Mechanism 1: Host-Synchronization Overlap Stall ($s_{\text{sync}}$).}
On Short-512 ($B = 1$, $8$ prompts, $675$ generated tokens: $8$ prefill plus $667$ post-prefill decode tokens over $106$ cycles), server-side steady decode timers measure $667 / (106 \times 450.6) = 13.96\,\text{ms/cycle}$ on \TRIDENTTwoG{} vs.\ $14.64\,\text{ms/cycle}$ ($427.6\,\text{tok/s}$) on \TRIDENTThreeG{} ($+680.0\,\mu\text{s/cycle}$; dividing all $675$ tokens gives $14.13$ vs.\ $14.49\,\text{ms/cycle}$ at $M = 0.0$ with the same $+0.36\,\text{ms}$ increment; Table~\ref{tab:microbench}, Figure~\ref{fig:horizon_microbench}b). As an additive first-order decomposition (not excluding stream-overlap interactions), isolated GPU kernels---$c_{\text{fixed}}(1) = +31.9 + 50.5 = +82.4\,\mu\text{s}$ plus amortized staging and $28$-layer replay ($+0.7 + 22.4 = +23.1\,\mu\text{s}$)---sum to $+105.5\,\mu\text{s/cycle}$ ($15.5\%$). A live $M = 0.0$ counterfactual ($0$ \texttt{topk(2)}, $0$ Gear~3, one \texttt{esc\_mask.any().item()} read over the identical $675$ tokens / $106$ cycles) adds $\ZeroTrigDeltaUs{}\text{/cycle}$ ($13.96 \to \ZeroTrigMsPerCyc{}$, $52.7\%$, $450.6 \to \ZeroTrigDecTps{}\,\text{tok/s}$), leaving $+216.0\,\mu\text{s}$ ($31.8\%$) as the 3-graph capture/dispatch residual (on Steady-512, $M = 0.0$ drops decode from $824.3$ to $\ZeroTrigSteadyDecTps{}$ vs.\ $802.8\,\text{tok/s}$ on 3G: $97.7\%$ of raw \texttt{tok/s} drop, ${\sim}70\%$ of cycle-time delta).

\begin{table}[t]
\centering
\footnotesize
\renewcommand{\arraystretch}{0.92}
\setlength{\tabcolsep}{1.65pt}
\caption{Batched forced decode (\texttt{t/s}) and full-$B$ step latency (\texttt{ms}) on prefix subsets $1..B$ of $32$ coding prompts ($2{,}048$ tok/req, $135$--$319$ steps/pt, H200). Post-EOS trajectory shifts drive \texttt{t/s} swings across subsets (prompt $\#0$ at $B = 1$: \texttt{accL} $14.84$ on 2G vs.\ $9.62$ Stock), while \texttt{ms} isolates step cost. \emph{Est.}\ is the within-run homogeneous-independence fit $1 - (1 - \hat{p}_B)^B$ ($\le 0.23\;\text{pp}$ residual). At $B = 32$, compaction lowers observed step latency by $3.95\,\text{ms}$ ($69.74 \to 65.79\,\text{ms}$; excess over 2G $+5.54 \to +1.59\,\text{ms}$, $+15.2\%$ decode \texttt{t/s}).}
\label{tab:batch_scaling}
\resizebox{\columnwidth}{!}{%
\begin{tabular}{@{}r*{12}{r}@{}}
\toprule
& \multicolumn{2}{c}{\textbf{Stock}} & \multicolumn{2}{c}{\textbf{\TRIDENTTwoG{}}} & \multicolumn{4}{c}{\textbf{3G Uncompacted}} & \multicolumn{3}{c}{\textbf{3G Compacted}} & \textbf{Comp.} \\
\cmidrule(lr){2-3}\cmidrule(lr){4-5}\cmidrule(lr){6-9}\cmidrule(lr){10-12}\cmidrule(l){13-13}
$B$ & \textbf{t/s} & \textbf{ms} & \textbf{t/s} & \textbf{ms} & \textbf{t/s} & \textbf{ms} & $\hat{P}_{\text{emp}}$ & \textbf{Est.} & \textbf{t/s} & \textbf{ms} & $\hat{P}_{\text{emp}}$ & $\Delta\textbf{t/s}$ \\
\midrule
$1$ & $670.9$ & $14.33$ & $1{,}225.2$ & $\mathbf{12.11}$ & $698.0$ & $15.20$ & $1.55\%$ & $1.55\%$ & $693.3$ & $15.31$ & $1.55\%$ & $-0.7\%$ \\
$2$ & $928.7$ & $\mathbf{17.00}$ & $1{,}272.1$ & $19.75$ & $644.3$ & $18.84$ & $5.33\%$ & $5.26\%$ & $643.9$ & $18.85$ & $5.33\%$ & $-0.1\%$ \\
$4$ & $2{,}971.7$ & $\mathbf{19.01}$ & $2{,}718.3$ & $21.72$ & $1{,}761.6$ & $24.16$ & $5.15\%$ & $5.05\%$ & $2{,}337.4$ & $23.80$ & $3.68\%$ & $+32.7\%$ \\
$8$ & $1{,}738.7$ & $30.77$ & $2{,}489.0$ & $30.11$ & $2{,}138.9$ & $32.61$ & $7.30\%$ & $7.07\%$ & $2{,}667.3$ & $\mathbf{29.73}$ & $11.03\%$ & $+24.7\%$ \\
$16$ & $3{,}513.3$ & $\mathbf{44.11}$ & $3{,}497.5$ & $45.08$ & $3{,}543.9$ & $45.28$ & $15.33\%$ & $15.53\%$ & $3{,}542.5$ & $44.74$ & $17.99\%$ & $0.0\%$ \\
$32$ & $5{,}117.9$ & $\mathbf{63.58}$ & $4{,}403.7$ & $64.20$ & $4{,}354.2$ & $69.74$ & $44.44\%$ & $44.60\%$ & $5{,}017.1$ & $65.79$ & $27.61\%$ & $+15.2\%$ \\
\bottomrule
\end{tabular}%
}
\end{table}

\begin{table*}[t]
\centering
\footnotesize
\renewcommand{\arraystretch}{0.92}
\setlength{\tabcolsep}{3.6pt}
\caption{Development-set mid-trajectory gear-switching sweep ($H \in \{0, 512, 1536, 2560, 4096, \infty\}$, running \TRIDENTThreeG{} for $t \le H$ and \TRIDENTTwoG{} for $t > H$) and diagnostic controls ($N = 295$, $1{\times}\text{H200}$, $M = 0.10, \gamma = 0.25, \delta = 0.60$). Under AIME ($N = 30$, $16\text{K}$ cap), $[w\text{w}/n\text{n}]$ separates wrong numeric answers ($w$) from unanswered timeouts ($n$; $1$ unclosed trace emitting a valid \texttt{\textbackslash boxed\{\}} answer before $16\text{K}$ is graded correct). Pairwise comparisons ($204$--$216/295$) have Holm-adjusted McNemar $p \in [0.58, 1.00]$ vs.\ \TRIDENTTwoG{} ($m = 9$ family; raw $p$: $H{=}512$: $\HorizonPFiveTwelve{}$; $1536$: $\HorizonPFifteenThirtySix{}$; $2560$: $\HorizonPTwentyFiveSixty{}$; $4096$: $\HorizonPFortyNinetySix{}$; $\infty$: $1.00$; Post-\texttt{</think>}: $\HorizonPPostThink{}$; Control-Lock: $\HorizonPCtrlLock{}$) and $p_{\text{Holm}} \ge 0.59$ vs.\ \TRIDENTThreeG{}. $^\dagger$Control-Token Lock is bit-identical to \TRIDENTThreeG{} on all $140$ AIME/GPQA/BFCL items while altering $9$ IFBench and $2$ ZebraLogic items.}
\label{tab:horizon_curve}
\resizebox{\textwidth}{!}{%
\begin{tabular}{@{}lrrrrrrrrrrrrrr@{}}
\toprule
\textbf{Gear Schedule / Control} & \textbf{Gear-3 Triggers} & \textbf{IFBench Triggers} & \textbf{Micro (/295)} & \textbf{Macro} & \textbf{Wall} & \textbf{Coll} & \textbf{Uncl} & \textbf{Term} & \textbf{BFCL} & \textbf{IFB} & \textbf{Zeb} & \textbf{LCR} & \textbf{GPQA} & \textbf{AIME $[w\text{w}/n\text{n}]$} \\
\midrule
Official SGLang Stock ($\delta{=}0.60$) & $0 / 149{,}269$ ($0.00\%$) & $0 / 19{,}666$ & 207 (70.17\%) & 70.55\% & 609.9s & \textbf{13} & 46 & 24 & 35 & 45 & 27 & 17 & 38 & $21\;[3\text{w}/6\text{n}]$ \\
\midrule
$H = 0$ (\TRIDENTTwoG{}, 2-Gear Throughout) & $0 / 138{,}720$ ($0.00\%$) & $0 / 18{,}903$ & 216 (73.22\%) & 73.98\% & \textbf{560.0s} & \textbf{13} & \textbf{36} & 28 & 33 & 47 & 29 & 14 & 39 & $26\;[1\text{w}/3\text{n}]$ \\
$H = 512$ (Fixed Token Cutoff) & $572 / 137{,}567$ ($0.42\%$) & $201 / 18{,}688$ & 208 (70.51\%) & 71.33\% & 583.9s & 19 & 39 & 25 & 35 & 45 & 32 & 14 & 33 & $24\;[1\text{w}/5\text{n}]$ \\
$H = 1536$ (Fixed Token Cutoff) & $1{,}485 / 139{,}546$ ($1.06\%$) & $405 / 19{,}295$ & 206 (69.83\%) & 70.69\% & 587.7s & 15 & 37 & 26 & 34 & 44 & 29 & 14 & 35 & $24\;[0\text{w}/6\text{n}]$ \\
$H = 2560$ (Fixed Token Cutoff) & $2{,}004 / 141{,}608$ ($1.42\%$) & $521 / 19{,}891$ & 204 (69.15\%) & 68.79\% & 594.2s & \textbf{13} & 41 & 22 & 34 & 44 & 29 & 14 & 39 & $22\;[0\text{w}/8\text{n}]$ \\
$H = 4096$ (Fixed Token Cutoff) & $2{,}490 / 141{,}780$ ($1.76\%$) & $546 / 20{,}264$ & 209 (70.85\%) & 70.38\% & 606.1s & \textbf{13} & 45 & 26 & 34 & 48 & 30 & 12 & 37 & $22\;[1\text{w}/7\text{n}]$ \\
$H = \infty$ (\TRIDENTThreeG{}, 3-Gear Throughout) & $3{,}126 / 138{,}453$ ($2.26\%$) & $546 / 20{,}264$ & 215 (72.88\%) & 73.24\% & 603.5s & 15 & 42 & 27 & 36 & 48 & 32 & 16 & 36 & $20\;[1\text{w}/9\text{n}]$ \\
\midrule
Post-\texttt{</think>} Switch (2G $\to$ 3G at \texttt{</think>}) & $108 / 138{,}939$ ($0.08\%$) & $35 / 19{,}373$ & 209 (70.85\%) & 71.67\% & 570.8s & 14 & 44 & 25 & 33 & 46 & 28 & 16 & 37 & $24\;[0\text{w}/6\text{n}]$ \\
Control-Token Lock (Pass-0 EOS/Stop Floor)$^\dagger$ & $3{,}069 / 137{,}614$ ($2.23\%$) & $514 / 18{,}863$ & 207 (70.17\%) & 70.48\% & 599.0s & 15 & 44 & 23 & 36 & 45 & 30 & 17 & 36 & $20\;[1\text{w}/9\text{n}]$ \\
\bottomrule
\end{tabular}%
}
\end{table*}

\paragraph{Mechanism 2: Batch Escalation and Graphed Sub-Batch Compaction.}
Table~\ref{tab:batch_scaling} profiles prefix subsets $1..B$ of $32$ coding prompts ($8\text{K}$--$15\text{K}$ context, $2{,}048$ forced tokens): because \texttt{ignore\_eos} trajectories vary across subsets (at $B = 1$, prompt $\#0$ reaches post-EOS \texttt{accL} $14.84$ on \TRIDENTTwoG{} vs.\ $9.62$ Stock and $10.61$ 3G, giving $1{,}225.2$ vs.\ $670.9\,\text{tok/s}$; Stock $B = 4$ likewise exceeds $B = 8$), \texttt{tok/s} reflects $-14\%$ to $+83\%$ post-EOS trajectory sensitivity, whereas \texttt{ms/step} measures step cost (\TRIDENTTwoG{} runs $+14\%$--$16\%$ at $B = 2, 4$ on longer committed prefixes before converging to $+2.2\%$ at $B = 16$ and $+0.97\%$ at $B = 32$). Under continuous batching, Gear~3 fires whenever \emph{any} row has $M_{\text{last}} < 0.10$, rising from $1.55\%$ ($B = 1$) to $44.44\%$ ($B = 32$). Under heterogeneous row rates $p_i$, independent escalation equals $1 - \prod_{i=1}^B (1 - p_i)$; plugging in within-run mean row-cycle rate $\hat{p}_B$ ($\hat{p}_1 = 1.55\%$ to $\hat{p}_{32} = 1.83\%$) yields a descriptive homogeneous-independence fit $1 - (1 - \hat{p}_B)^B$ within $\le 0.23\;\text{pp}$ ($B = 1$ is an identity; binomial $\text{SE} \approx 0.9$--$4.3\;\text{pp}$ across $n = 135$--$319$ steps).

Because triggered steps escalate only $\bar{k}_{\text{esc}} = 1.00$--$1.35$ rows ($91.9\%$ MoE routing overlap), \emph{graphed sparse sub-batch compaction} stages only the $k_{\text{esc}}$ active rows into a minimal Gear~3 sub-batch. At $B = 32$, compaction lowers observed step latency from $69.74$ to $65.79\,\text{ms/step}$ ($-3.95\,\text{ms/step}$), cutting excess over \TRIDENTTwoG{} from $+5.54$ to $+1.59\,\text{ms/step}$ (over Stock: $+6.16 \to +2.21\,\text{ms/step}$) and lifting decode throughput by $+15.2\%$ ($4{,}354.2 \to 5{,}017.1\,\text{tok/s}$, $2{,}534.2$ E2E). Dividing $(T_i - T_{2\text{G}}) / \hat{P}_i$ lowers \emph{apparent excess latency per escalated step} from $12.47$ to $5.76\,\text{ms}$, but has two confounds: (i) free-running trajectory drift shifted $\hat{P}_{\text{emp}}$ from $44.44\%$ to $27.61\%$, and (ii) dividing by $\hat{P}_i$ folds fixed overhead $(c_{\text{fixed}} + s_{\text{sync}}) / \hat{P}_i$ and subset jitter into the quotient (yielding noisy/negative ratios at $B \in \{8, 16\}$). Even at $5.76\,\text{ms}$, apparent per-escalation excess across $32$ active $8\text{K}$--$15\text{K}$ requests exceeds solo $B = 1$'s ${\sim}0.8\,\text{ms}$ replay and stalls $B - k_{\text{esc}}$ co-batched rows, while static $1{:}1$ pool routing (\TRIDENTDisagg{}, \S\ref{sec:holdout_eval}) idles the 3G GPU for $66.3\%$ of holdout wall time.

\paragraph{Post-Hoc Full-Suite Cost Accounting.}
As a first-order order-of-magnitude consistency check (not a parameter-free out-of-sample prediction), we compare full-suite single-GPU wall overheads against Eq.~\eqref{eq:cost_ledger} at client concurrency $16$ ($B \le 16$, $\bar{B} \approx 12$--$14$, $T_{2\text{G}}(\bar{B}) \approx 35$--$39\,\text{ms/step}$, $p \approx 2.23\% \implies P_{\text{batch}} \approx 20\%$--$27\%$ across bulk and tail steps). Fixed and host-sync overhead ($+0.36$--$0.57\,\text{ms}$ at $B = 1$) is $+1.0\%$--$1.5\%$ of a ${\sim}37\,\text{ms}$ full-batch step (up to $+3\%$--$4\%$ during $B = 1$ tail drain and serialized \emph{Terminal-Agent} turns), conditional Gear~3 replay adds ${\sim}1\%$--$3\%$ compacted vs.\ ${\sim}3\%$--$6\%$ uncompacted step time, and workload volume shifts by $-0.8\%$ row-cycles ($-2.0\%$ tokens) on Holdout vs.\ $+1.4\%$ single-turn tokens ($+9.4\%$ on serialized $B = 1$ \emph{Terminal-Agent}, $50.6 \to 61.5\,\text{s}$) on Dev---matching in order of magnitude the observed single-GPU slowdowns on Holdout ($+5.6\%$, $574.5\,\text{s}$ [$K = 1$] vs.\ \HoldoutKFiveTwoGWall{}) and Dev ($+7.8\%$, $560.0 \to 603.5\,\text{s}$; $+6.6\%$ on batched single-turn suites).

\begin{table*}[t]
\centering
\footnotesize
\renewcommand{\arraystretch}{0.94}
\setlength{\tabcolsep}{3.5pt}
\caption{Primary evaluation on the untouched $318$-item blind holdout ($0$ ID/prompt overlap against the $295$-item dev set and $1{,}501$ training/pool rows; frozen $\gamma = 0.25, M = 0.10$, Official Clover SGLang $\delta = 0.60$, greedy $T = 0.0$). Primary $1{\times}\text{H200}$ Stock and \TRIDENTTwoG{} report $K = 5$ fresh server boots: fixed-order greedy outputs are identical across boots ($0/318$ item variance), so $K = 5$ $\text{mean} \pm \text{SD}$ replicates wall-clock latency (\textbf{bold}: $5/5$-boot speedup). Accuracy columns report Micro $\Delta$ with $10\text{K}$-resample stratified paired bootstrap $95\%$ CIs and two-sided McNemar $p$ vs.\ $1{\times}\text{H200}$ Stock (all $p \ge 0.22$, MDE ${\approx}5.8\;\text{pp}$; no accuracy cells bolded). $^\dagger$Active GPU1 (3G) / GPU0 (2G) pool wall seconds; all $30$ AIME and $138$ GPQA items ran on Pool-2G ($1$--$2$ item shifts vs.\ $1{\times}\text{H200}$ 2G reflect batch-composition drift, \S\ref{sec:methodology}).}
\label{tab:holdout_primary}
\resizebox{\textwidth}{!}{%
\begin{tabular}{@{}lrrrrrrrrrr@{}}
\toprule
\textbf{System Configuration} & \textbf{AIME} & \textbf{GPQA} & \textbf{Zebra} & \textbf{BFCL} & \textbf{IFB} & \textbf{Micro (\%)} & \textbf{Macro (\%)} & \textbf{Paired Micro $\Delta$ [95\% CI]} & \textbf{McNemar $p$} & \textbf{Wall (s)} \\
\midrule
\HoldoutTableRows
\bottomrule
\end{tabular}%
}
\end{table*}

\begin{figure*}[t]
    \centering
    \includegraphics[width=0.77\textwidth]{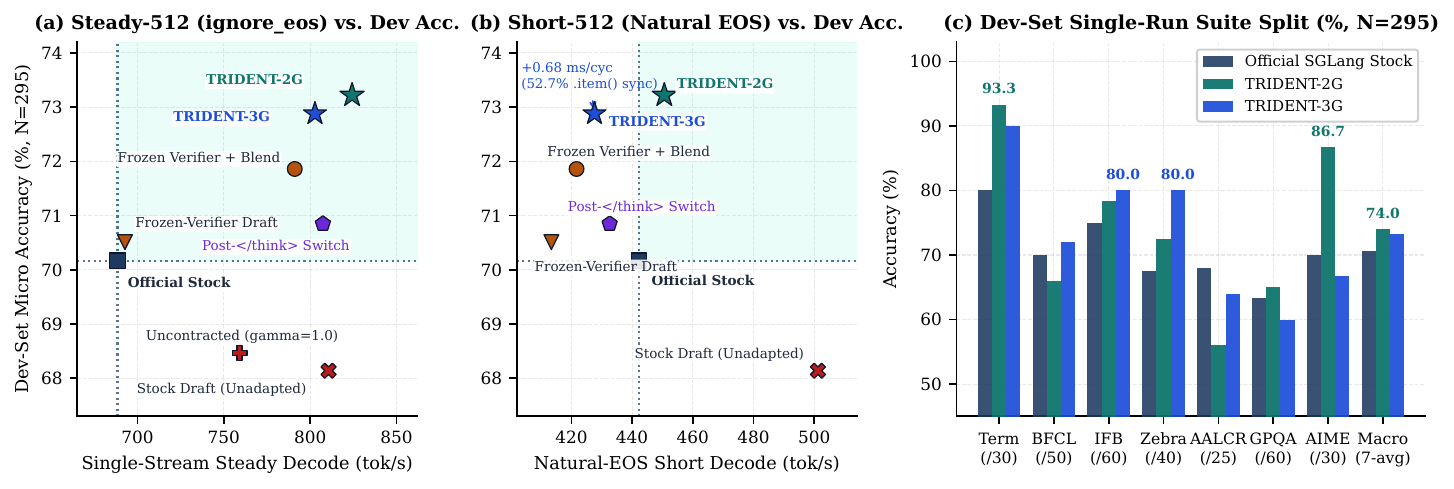}
    \caption{Development-set ($N = 295$) accuracy--throughput trade-offs across single-stream speed microbenchmarks and single-run suite breakdown ($1{\times}\text{H200}$, Official Clover SGLang $\delta = 0.60$). (a, b) \TRIDENTTwoG{} ($824.3\,\text{tok/s}$ forced Steady-512, $450.6\,\text{tok/s}$ natural-EOS Short-512, $73.22\%$ dev micro) improves steady throughput over Official Stock ($688.4$ / $442.3\,\text{tok/s}$, $70.17\%$, dev McNemar $p = \DevRunOneTwoGMcNemarP{}$), whereas drafter-only adaptation against a frozen verifier yields no gain ($692.7$ / $413.4\,\text{tok/s}$). (c) Single-run dev suite counts shift between \TRIDENTTwoG{} (AIME $86.7\%$) and \TRIDENTThreeG{} (ZebraLogic $80.0\%$), reflecting $16{:}16$ trajectory-bifurcation trade-offs (\S\ref{sec:trajectory_bifurcation}) that do not generalize in a fixed suite direction on Blind Holdout (Table~\ref{tab:holdout_primary}).}
    \label{fig:tradeoff_suites}
\end{figure*}

\subsection{From Local Block NLL to Free-Running Trajectories: Bifurcation Audit and Diagnostic Controls}
\label{sec:trajectory_bifurcation}

\begin{table*}[t]
\centering
\footnotesize
\renewcommand{\arraystretch}{0.92}
\setlength{\tabcolsep}{2.9pt}
\caption{Development-set ($N = 295$, $7$ suites) ablations and $2{\times}\text{H200}$ comparison on Official Clover SGLang ($\delta = 0.60$; $17$-configuration ledger plus $4$ horizon schedules [$21$ single-GPU dev runs total] and collision audits in Tables~\ref{tab:horizon_curve}, \ref{tab:app_full_waves}--\ref{tab:app_collisions}). \texttt{Coll}/\texttt{Uncl} count $2$-gram stutters and unclosed \texttt{<think>} over $265$ single-turn items. Two-sided paired McNemar $p$ vs.\ \TRIDENTTwoG{} ($m = 9$ Holm-adjusted $p$ in parentheses; conservative bounds across $m = 16$ give $p_{\text{adj}} \ge 0.57$ and across all $m = 20$ non-2G dev runs give $p_{\text{adj}} \ge 0.71$): Stock $p = \DevRunOneTwoGMcNemarP{}$, \TRIDENTThreeG{} $p = \DevRunOneThreeGvsTwoGMcNemarP{}$ ($1.00$), Stock Draft $p = \AblPStockDraft{}$ ($\AblPStockDraftHolm{}$; Step-$30$ verifier), Double-DPO $p = \AblPDoubleDPO{}$ ($\AblPDoubleDPOHolm{}$); $2{\times}\text{H200}$: \TRIDENTTwoG{}-DP vs.\ Stock-DP $p = \DevTwoGDPvsStockDPP{}$, vs.\ \TRIDENTDisagg{} $p = \DevTwoGDPvsDisaggP{}$. Boldface highlights best systems/hygiene metrics per GPU tier.}
\label{tab:dev_ablations}
\resizebox{\textwidth}{!}{%
\begin{tabular}{@{}ll*{18}{r}@{}}
\toprule
& & \multicolumn{2}{c}{\textbf{Dev Aggregate}} & & \multicolumn{3}{c}{\textbf{Short-512 ($B{=}1$)}} & \multicolumn{3}{c}{\textbf{Steady-512 ($B{=}1$)}} & \multicolumn{2}{c}{\textbf{Hygiene}} & \multicolumn{7}{c}{\textbf{Dev Suite Correct Counts ($N = 295$)}} \\
\cmidrule(lr){3-4}\cmidrule(lr){6-8}\cmidrule(lr){9-11}\cmidrule(lr){12-13}\cmidrule(l){14-20}
\textbf{Configuration} & \textbf{Hardware \& Mechanism} & \textbf{Micro (/295)} & \textbf{Macro} & \textbf{Wall} & \textbf{Dec} & \textbf{E2E} & \textbf{\texttt{e2e\_s}} & \textbf{Dec} & \textbf{E2E} & \textbf{\texttt{accL}} & \textbf{Coll} & \textbf{Uncl} & \textbf{Term} & \textbf{BFCL} & \textbf{IFB} & \textbf{Zeb} & \textbf{LCR} & \textbf{GPQA} & \textbf{AIME} \\
\midrule
Official SGLang Stock & $1{\times}\text{H200}$, Frozen Stock 2-Gear & 207 (70.17\%) & 70.55 & 609.9s & 442.3 & 191.5 & 3.667 & 688.4 & 532.9 & 9.02 & \textbf{13} & 46 & 24 & 35 & 45 & 27 & 17 & 38 & 21 \\
Frozen-Verifier Draft & $1{\times}\text{H200}$, Adapted Draft + Stock G2 & 208 (70.51\%) & 71.43 & 630.1s & 413.4 & 196.8 & 4.020 & 692.7 & 525.7 & 9.57 & 14 & 42 & 26 & 35 & 45 & 30 & 15 & 34 & 23 \\
Frozen Verifier + Blend & $1{\times}\text{H200}$, Stock G2 + Blended G3 & 212 (71.86\%) & 72.43 & 627.4s & 421.7 & 198.7 & 3.971 & 791.1 & 580.7 & \textbf{11.01} & 14 & 38 & 25 & 39 & 44 & 32 & 16 & 35 & 21 \\
\midrule
Stock Draft (Unadapted G1) & $1{\times}\text{H200}$, Step-30 SCA + Stock G1 & 201 (68.14\%) & 67.60 & \textbf{555.6s} & \textbf{501.2} & 192.3 & \textbf{3.349} & 810.7 & 604.3 & 10.45 & 23 & 45 & 23 & 36 & 43 & 27 & 13 & 38 & 21 \\
Uncontracted Draft ($\gamma{=}1.0$) & $1{\times}\text{H200}$, In-Place SCA + $\gamma{=}1.0$ G1 & 202 (68.47\%) & 69.79 & 562.1s & 420.3 & \textbf{213.8} & 4.191 & 759.1 & 573.3 & 10.19 & 15 & 39 & 26 & 31 & 42 & 29 & 16 & 36 & 22 \\
\TRIDENTTwoG{} ($\gamma{=}0.25$) & $1{\times}\text{H200}$, In-Place SCA + $\gamma{=}0.25$ G1 & 216 (73.22\%) & 73.98 & 560.0s & 450.6 & 187.5 & 3.599 & \textbf{824.3} & \textbf{609.5} & 10.78 & \textbf{13} & \textbf{36} & 28 & 33 & 47 & 29 & 14 & 39 & 26 \\
\midrule
Sequential Double-DPO G3 & $1{\times}\text{H200}$, In-Place SCA + DPO G3 & 203 (68.81\%) & 68.95 & 677.7s & 418.8 & 172.6 & 3.841 & 727.7 & 550.6 & 10.61 & \textbf{13} & 39 & 23 & 35 & 42 & 30 & 14 & 37 & 22 \\
\TRIDENTThreeG{} ($M{=}0.10$) & $1{\times}\text{H200}$, In-Place SCA + Pure-CE G3 & 215 (72.88\%) & 73.24 & 603.5s & 427.6 & 176.4 & 3.843 & 802.8 & 594.9 & 10.89 & 15 & 42 & 27 & 36 & 48 & 32 & 16 & 36 & 20 \\
Post-\texttt{</think>} Switch & $1{\times}\text{H200}$, 2G in \texttt{<think>} $\to$ 3G Post & 209 (70.85\%) & 71.67 & 570.8s & 432.6 & 180.7 & 3.753 & 807.4 & 592.4 & 10.89 & 14 & 44 & 25 & 33 & 46 & 28 & 16 & 37 & 24 \\
\midrule
Official Stock-DP & $2{\times}\text{H200}$, Data-Parallel Stock & \StockDPMicro{} & \StockDPMacro{} & \StockDPWall{} & --- & --- & --- & --- & --- & --- & \StockDPSafety{} & \StockDPSuites{} \\
\DevTwoGDPRow
\TRIDENTDisagg{} (Static 1:1) & $2{\times}\text{H200}$, Pool-2G + Pool-3G ($1.02\%$) & \DisaggMicro{} & \DisaggMacro{} & \DisaggWall{} & --- & --- & --- & --- & --- & --- & \DisaggSafety{} & \DisaggSuites{} \\
\bottomrule
\end{tabular}%
}
\end{table*}

In teacher-forced $32$-token reference-block evaluation (Table~\ref{tab:block_recurrence_audit}), zero-writeback recurrence lowers NLL by $+0.0275\;\text{nats}$ ($+0.46\%$ net top-$1$ correction). Under live $1$-token causal boundary refinement on self-generated prefixes (where local $1$-token NLL is unmeasured), we observe no statistically detectable aggregate accuracy difference between \TRIDENTTwoG{} and \TRIDENTThreeG{} on Development ($216$ vs.\ $215/295$, $p = 1.00$) or Blind Holdout ($226$ vs.\ $227/318$, $p = 1.00$), with single-run suite shifts reversing sign across splits (AIME $26 \to 20$ Dev vs.\ $21 \to 22$ Holdout; ZebraLogic $29 \to 32$ Dev vs.\ $32 \to 30$ Holdout).

\paragraph{Paired First-Divergence Trajectory Audit ($N = 265$ Single-Turn Dev Items).}
Because zero-writeback recurrence writes nothing into GDN or KV caches, it alters future generation solely via discrete token choices. Auditing all $265$ single-turn dev items ($6$ non-Terminal suites) shows why end-to-end task accuracy is a blunt instrument for sparse local refinement:
\begin{enumerate}[leftmargin=1.35em,itemsep=1.0pt,topsep=1.5pt]
    \item \emph{Early \texttt{<think>} Bifurcation and Execution-Path Drift:} Only $13/265$ ($4.9\%$) items produce identical outputs ($10/50$ in BFCL-v4); $252/265$ ($95.1\%$) diverge, with $251/252$ bifurcating inside \texttt{<think>} at output-length quartiles of $2.5\%$, $6.4\%$, and $17.0\%$ ($111$ longer under 3G, $111$ shorter; total tokens $+1.4\%$, $875{,}416 \to 887{,}945$). Among $24$ zero-trigger items (an endogenously selected low-uncertainty subset), $15/24$ still diverged from \TRIDENTTwoG{} ($10$ BFCL, $3$ IFBench, $1$ AIME, $1$ AA-LCR) due to 3-graph numerical/boundary-path differences, so observed divergence mixes sparse Gear~3 flips with graph-path drift (\S\ref{sec:limitations}).
    \item \emph{Directional Budget-Exhaustion Asymmetry ($16 : 16$ Cancellation):} Across the $265$ items ($172$ both correct, $61$ both wrong), \TRIDENTThreeG{} wins $16$ items ($4$ each in ZebraLogic, IFBench, BFCL-v4, AA-LCR) and loses $16$ ($6$ AIME, $3$ GPQA, $3$ IFBench, $2$ AA-LCR, $1$ ZebraLogic, $1$ BFCL-v4): $11/16$ wins fix wrong finished \TRIDENTTwoG{} answers ($5/16$ rescue \TRIDENTTwoG{} timeouts), whereas \emph{$13/16$ ($81.3\%$) of \TRIDENTThreeG{} losses exhaust the token budget inside unclosed \texttt{<think>}} (mean length $6{,}664 \to 9{,}227$ tokens, including $6/6$ Dev AIME losses at the $16{,}384$-token cap; $3/16$ finish wrong).
\end{enumerate}

\paragraph{Diagnostic Controls.}
Three targeted interventions probe specific mechanisms on the dev panel (Table~\ref{tab:horizon_curve}, Figure~\ref{fig:horizon_microbench}a, Appendix~\ref{app:probes}):
\begin{enumerate}[leftmargin=1.35em,itemsep=1.0pt,topsep=1.5pt]
    \item \emph{Control-Token Lock:} Enforcing a LogSumExp-calibrated Pass-0 floor on \texttt{</think>}, EOS, and stop logits inside Gear~3 produces bit-for-bit identical outputs to \TRIDENTThreeG{} across all $140$ AIME, GPQA, and BFCL items ($659$, $1{,}067$, and $71$ identical triggers), ruling out direct termination-logit suppression on math/STEM/tool suites while altering $9$ IFBench and $2$ ZebraLogic items ($207/295$ overall).
    \item \emph{Mid-Trajectory Gear Switching:} Switching from 3G to 2G after $H \in \{512, 1536, 2560, 4096\}$ tokens or activating 3G only after \texttt{</think>} (\emph{Post-\texttt{</think>} Switch}, $-96.5\%$ triggers) scores $204$--$209/295$ ($H = 4096$ reaches IFBench's $4{,}096$-token cap with zero switches on that suite). Pairwise comparisons have Holm-adjusted McNemar $p \in [0.58, 1.00]$ vs.\ \TRIDENTTwoG{} ($m = 9$) and $p_{\text{Holm}} \in [0.59, 0.71]$ vs.\ \TRIDENTThreeG{}. An exploratory post-hoc pooled per-item contrast ($10\text{K}$ stratified paired bootstrap of interior minus endpoint mean, unadjusted for endpoint selection) is $-2.97\;\text{pp}$ micro ($p = 0.0064$), or $-1.88\;\text{pp}$ ($[-4.17, +0.42]\;\text{pp}$, $p = 0.13$) across the five short/medium single-turn suites excluding \emph{Terminal-Agent} and \emph{AA-LCR}; mid-request switching thus offers no accuracy benefit. Activation profiling (Appendix~\ref{app:probes}, Table~\ref{tab:app_probe_p1}) documents baseline hybrid persistence: unaddressed BD-GDN directions decay at scalar $\prod \alpha_j$ ($0.182$ mean retention at $1{,}024$ tokens; \texttt{</think>} gate pulse $\bar{\alpha}: 0.841 \to 0.617$), while GQA directs $62.5\%$ of post-\texttt{</think>} attention to \texttt{<think>} KV entries.
    \item \emph{Intra-Block Rollback and Router-Unbound Length Training:} On a $130$-item subset (IFBench, ZebraLogic, AIME; Appendix Table~\ref{tab:app_probes_p2_p3}), rolling back non-argmax $\delta = 0.60$ draft tokens \citep{xiang2026retrace} lowers scores ($100 \to 98 \to 97 \to 96/130$ at $679$ rollbacks), and our tested router-unbound length-penalized Gear~3 variants (unbinding all $19$ MoE routers \citep{zeng2026mimimo} with inverse-length weighting \citep{zhang2026loopdistill} at $M \in \{0.10, 0.18\}$) score $94$--$95/130$, failing to curb AIME timeouts ($8$ vs.\ $9$) without modifying Pass-0.
\end{enumerate}

\section{End-to-End Empirical Evaluation}
\label{sec:evaluation}

\subsection{Untouched 318-Item Blind Holdout and Multi-GPU Deployment}
\label{sec:holdout_eval}

Table~\ref{tab:holdout_primary} reports our frozen evaluation on the untouched $318$-item blind holdout:
\begin{enumerate}[leftmargin=1.35em,itemsep=1.0pt,topsep=1.5pt]
    \item \emph{Replicated Wall-Clock Savings with No Detectable Holdout Accuracy Shift:} Across $K = 5$ boots on $1{\times}\text{H200}$ (concurrency $16$), \TRIDENTTwoG{} cuts holdout wall time by $-4.2\%$ (\HoldoutKFiveStockWall{} $\to$ \HoldoutKFiveTwoGWall{}; all $5$ 2G boots [$538.8$--$555.2\,\text{s}$] beat all $5$ Stock boots [$563.2$--$580.4\,\text{s}$]) via $-4.2\%$ shorter outputs (AIME tokens $279{,}383 \to 253{,}800$) and $-19.2\%$ fewer unclosed \texttt{<think>} ($78 \to 63$) at invariant \texttt{accL} ($6.41$ vs.\ $6.38$; $+0.05\%$ effective \texttt{tok/s}). Accuracy shifts from $68.87\%$ ($219/318$, $70.49\%$ macro) to $71.07\%$ ($226/318$, $74.32\%$ macro): $\HoldoutRunOneTwoGMicroDelta{}$ micro ($95\%$ CI \HoldoutRunOneTwoGMicroCI{}, McNemar $p = \HoldoutRunOneTwoGMcNemarP{}$, $25$ vs.\ $18$; macro $\HoldoutRunOneTwoGMacroDelta{}$, \HoldoutRunOneTwoGMacroCI{}), showing no statistically detectable aggregate holdout accuracy difference (MDE ${\approx}5.8\;\text{pp}$).
    \item \emph{No Statistically Detectable Holdout Gain from Sparse Recurrence:} Compacted \TRIDENTThreeG{} ($K = 1$, $2.23\%$ row-cycle triggers, $4{,}179 / 187{,}601$) scores $227/318$ ($71.38\%$ micro, $74.28\%$ macro), with no statistically detectable aggregate holdout accuracy difference from \TRIDENTTwoG{} ($+0.31\;\text{pp}$ micro, \HoldoutRunOneThreeGvsTwoGMicroCI{}, $p = \HoldoutRunOneThreeGvsTwoGMcNemarP{}$, $20$ vs.\ $19$) while running $+5.6\%$ slower ($574.5\,\text{s}$ vs.\ \HoldoutKFiveTwoGWall{}), consistent with Eq.~\eqref{eq:cost_ledger}.
    \item \emph{Symmetric Data Parallelism Outperforms Static 1:1 Pool Disaggregation:} On $2{\times}\text{H200}$, static $1{:}1$ \TRIDENTDisagg{} ($0.06\,\text{ms/req}$ router) scores $228/318$ ($71.70\%$, $p = \HoldoutRunOneDisaggMcNemarP{}$ vs.\ Stock), but Pool-3G finishes $141$ structured items in $143.8\,\text{s}$ and idles $282.6\,\text{s}$ ($66.3\%$) while Pool-2G drains $177$ AIME/GPQA/long-IF items in $426.4\,\text{s}$ \citep{zhong2024distserve} ($21 \to 22$ AIME, $85 \to 87$ GPQA reflect co-batching drift, \S\ref{sec:methodology}). On $2{\times}\text{H200}$ dev ($N = 295$, Table~\ref{tab:dev_ablations}), \TRIDENTDisagg{} is $10.0\%$ slower than Stock-DP ($339.9$ vs.\ $309.0\,\text{s}$; $212$ vs.\ $205$, $p = \DevDisaggvsStockDPP{}$), whereas symmetric \TRIDENTTwoG{}-DP scores $214/295$ ($72.54\%$, $34$ unclosed) in $285.4\,\text{s}$---$-7.6\%$ ($-23.6\,\text{s}$) faster than Stock-DP ($p = \DevTwoGDPvsStockDPP{}$) and $-54.5\,\text{s}$ faster than \TRIDENTDisagg{} ($p = \DevTwoGDPvsDisaggP{}$).
\end{enumerate}

\subsection{Development Ablations and Verification Suite}
\label{sec:dev_ablations_verif}

Table~\ref{tab:dev_ablations} and Figure~\ref{fig:tradeoff_suites} summarize ablations across the $295$-item dev set. Relative to Official Stock ($207/295 = 70.17\%$, $609.9\,\text{s}$, $46$ unclosed \texttt{<think>}), \TRIDENTTwoG{} scores $216/295$ ($73.22\%$ micro, $+3.05\;\text{pp}$, $95\%$ CI \DevRunOneTwoGMicroCI{}, McNemar $p = \DevRunOneTwoGMcNemarP{}$) in $560.0\,\text{s}$ ($-8.2\%$), cutting unclosed \texttt{<think>} to $36$ at $13/265$ collision parity. Unit and CUDA parity tests verify FP32 tangent merge, fused GDN/GQA/MoE slicing, 2D slot-local penalties, sub-batch compaction, and bit-exact GDN non-mutation; code, SGLang overlays, scripts, and weights are archived for reproduction (Appendix~\ref{app:training_repro}, Tables~\ref{tab:app_memory_hparams}--\ref{tab:app_repro_cli}).

\section{Related Work}
\label{sec:related_work}

\paragraph{Block-Diffusion and Hybrid MoE Serving.}
Masked and block-diffusion LMs \citep{sahoo2024mdlm,arriola2025bd3lm,nie2025llada,llada22026,flung2026} amortize bandwidth via parallel block generation, scaling to diffusion MoE serving (\textsc{Sillage} \citep{sillage2026}), tri-mode models \citep{nemotrondiff2026}, remasking (\textsc{ReTrace} \citep{xiang2026retrace}), and hybrid BD-GDN + MoE in \texttt{Clover-35B-A3B-Preview} \citep{yang2025gdn,clover2026}. We complement kernel optimizations by showing how post-training and recurrence interact with overlap-scheduled relaxed self-speculation.

\paragraph{Speculative Verification and Shared-Prefix Alignment.}
Relaxed verification trades lossless matching \citep{leviathan2023speculative} for longer prefixes via log-probability slack or cascades \citep{bachmann2025judge,narasimhan2025cascades,zheng2024sglang}. Extending length-normalized preference optimization \citep{rafailov2023dpo,meng2024simpo}, we couple verifier gradient balance to drafter contraction, showing real wall-time savings stem from trajectory conciseness rather than forced-decode block length.

\paragraph{Looped Transformers and Cache-Constrained Recurrence.}
Prior recurrent-depth studies \citep{dehghani2019universal,giannou2023looped,geiping2025huginn,zhu2025ouro,bae2025mor,lee2026loopmdm,basil2026,loopeddit2026,liu2026loopcd,alodlm2026,loopd2026,loopmax2026,specloop2026,zeng2026mimimo,zhang2026loopdistill,xie2026frozenkv,guilhot2026depth} examine $170\text{M}$--$8\text{B}$ dense models or writable caches; we separate zero-writeback teacher-forced block efficacy from host-sync stalls, batched escalation, and live trajectory bifurcation at $35\text{B}$ scale.

\section{Threats to Validity and Limitations}
\label{sec:limitations}

\paragraph{Single Backbone, Runtime, and Seed.}
We study one hybrid model (\texttt{Clover-35B-A3B-Preview}) in Official Clover SGLang ($\delta = 0.60$, H200) with one training seed; while Eq.~\eqref{eq:cost_ledger} captures general overlap-scheduler and batched structure, magnitudes ($c_{\text{fixed}}, s_{\text{sync}}, C_{\text{esc}}, \delta$) are engine-specific.

\paragraph{Development Selection, Causal Isolation, and Power.}
Hyperparameters ($\beta, \lambda_{\text{anc}}, \gamma, M, H$) were explored across $21$ single-GPU dev runs ($17$ adapter runs plus $4$ horizon cutoffs; $N = 295$), our unadapted-drafter run used a Step-$30$ verifier without a $7$-suite $\gamma = 0$ Step-$50$ control, and Table~\ref{tab:block_recurrence_audit}'s $128$ validation traces also monitored loss-gate selection. Three future controls are needed for clean causal isolation: (i) matched-state, matched-mask kernel replay across $(B, k_{\text{esc}})$ to separate pure compaction speedup from $\hat{P}_{\text{emp}}$ drift (\S\ref{sec:cost_ledger}), (ii) fixed-prefix $1$-token causal boundary NLL audits on live self-generated prefixes (\S\ref{sec:gear3_design}), and (iii) full-panel 3-graph shadow/no-op controls ($M = 0.0$ and Pass-0 retention) to separate token flips from 3-graph drift ($15/24$ zero-trigger divergences, \S\ref{sec:trajectory_bifurcation}). Holdout accuracy shifts ($N = 318$, MDE ${\approx}5.8\;\text{pp}$, $\HoldoutRunOneTwoGMicroDelta{}$, $p = \HoldoutRunOneTwoGMcNemarP{}$) establish no statistically detectable aggregate difference rather than equivalence.

\paragraph{Task Domains, Decontamination, and Workloads.}
Although ID and SHA-256 filtering removed $289$ overlaps ($0$ overlap across $1{,}501$ rows), preference pairs share suite domains and hashing cannot exclude programmatic template similarity. Open-horizon math (\emph{AIME}, $16\text{K}$ cap) couples verbosity to timeouts, and evaluations use closed-loop fixed concurrency ($16$ on suites, $B \le 16$; $B \le 32$ on sweeps) rather than open-loop arrivals or device-side conditional graphs (\texttt{cudaGraphConditionalHandle}).

\section{Conclusion}
\label{sec:conclusion}

In overlap-scheduled, shared-cache relaxed self-speculative serving of \texttt{Clover-35B-A3B-Preview} ($\delta = 0.60$), step-level microbenchmark and teacher-forced block gains diverge from free-running trajectory outcomes. Co-aligning the $17$-token verifier in-place via \textsc{SCA} with a contracted co-distilled $16$-token drafter (\TRIDENTTwoG{}, $\gamma = 0.25$) lifts forced steady decode by $+19.7\%$, yet cuts real-workload wall time ($-4.2\%$ across $5/5$ holdout boots; $-7.6\%$ dev wall under $2{\times}\text{H200}$ DP; $+0.97\%$ $B = 32$ step delta) via shorter trajectories at invariant ${\sim}6.4$ committed tokens/cycle ($+0.05\%$ effective \texttt{tok/s}), with no statistically detectable aggregate holdout accuracy difference ($p = 0.36$). Zero-writeback recurrence (\TRIDENTThreeG{}) lowers teacher-forced $32$-token reference-block NLL by $+0.0275\;\text{nats}$ (within $0.0010\;\text{nats}$ of two-stream refresh) and cuts observed $B = 32$ step latency by $3.95\,\text{ms/step}$ ($69.74 \to 65.79\,\text{ms}$, $+15.2\%$ decode \texttt{tok/s}) via graphed sub-batch compaction, yet under live $1$-token causal boundary deployment host-sync stalls, batch escalation, early \texttt{<think>} divergence, graph-path drift, and budget timeouts yield no statistically detectable aggregate holdout accuracy difference ($p = 1.00$), motivating device-side conditional graphs and matched-boundary training.

\clearpage
{\footnotesize
\raggedbottom
\setlength{\bibsep}{0.22pt}
\bibliographystyle{unsrtnat}
\bibliography{references}
}

\clearpage
\appendix

\section{Preliminary Offline Block-Diffusion Diagnostics}
\label{app:stage2}

Table~\ref{tab:foundational_diag} records the two offline block-diffusion audits ($T \in \{2, 3\}$ over Core $L_{12..27}$ and Coda $L_{28..39}$, $245.27\text{M}$ adapter parameters) referenced in \S\ref{sec:bg_clover}: (A) a $7$-arm causal state-severance ablation on $96$ unseen GSM8K items and $45$ reasoning traces, showing that at matched depth $T = 2$, severing inter-pass recurrent state $s_0$ and cross-pass mixing while retaining $100\%$ active LoRA weights sacrifices $+0.5377\;\text{nats}$ ($19.4\%$) on GSM-96 and $+0.1224\;\text{nats}$ ($10.0\%$) on R1-45 of the Stock-to-$T{=}2$ block-diffusion NLL reduction (with $T = 3$ reaching $2.3581$ and $1.4014\;\text{nats}$); and (B) a $150$-item decoding comparison across HumanEval-$15$, GSM8K-$120$, and MATH L4/5-$15$, showing that sharper looped marginals induce multi-digit island collisions under non-contiguous \texttt{LowConfidence} commitment ($84.67\% \to 66.67\%$), which are resolved by contiguous prefix commitment ($+13.33\;\text{pp}$, $120/150$) and causal self-speculative verification ($131^\star/150$, an agreement-preserving subset projection from $19/23$ won on the $23$ Stock-vs.-Contiguous disagreement items).

\begin{table}[!htb]
\centering
\footnotesize
\renewcommand{\arraystretch}{0.94}
\setlength{\tabcolsep}{3.4pt}
\caption{Offline block-diffusion diagnostics motivating contiguous prefix verification and latent state transmission. \emph{Top:} $7$-arm state-severance ablation (block-diffusion NLL in nats; matched-depth $T = 2$ severance gap is $+0.5377$ on GSM-96 and $+0.1224$ on R1-45). \emph{Bottom:} $150$-item non-contiguous vs.\ contiguous prefix decoding audit. $^\star$Agreement-preserving subset projection evaluated on the $23$ disagreement items ($19/23$ won vs.\ Stock $15/23$, holding the $127$ agreement items fixed).}
\label{tab:foundational_diag}
\resizebox{\columnwidth}{!}{%
\begin{tabular}{@{}lcccc@{}}
\toprule
\textbf{Diagnostic A: 7-Arm Loop Attribution} & \textbf{R1-45 NLL} & \textbf{R1-45 PPL} & \textbf{GSM-96 NLL} & \textbf{GSM-96 PPL} \\
\midrule
Stock Clover ($T = 1$, frozen) & 2.6660 & 14.38 & 5.2583 & 192.15 \\
Pure Loop w/o LoRA ($T = 2$) & 1.9453 & 7.00 & 3.3647 & 28.93 \\
Anchor-Only ($T = 2$, sever $s_0$ \& Mixer, $100\%$ LoRA) & 1.5691 & 4.80 & 3.0244 & 20.58 \\
Sever Entry $s_0$ Only ($T = 2$) & 1.4942 & 4.46 & 2.7189 & 15.16 \\
Sever Cross-Pass Mixer Only ($T = 2$) & 1.4931 & 4.45 & 2.6501 & 14.15 \\
Full Recurrent Adapter ($T = 2$) & 1.4467 & 4.25 & 2.4867 & 12.02 \\
Full Recurrent Adapter ($T = 3$) & \textbf{1.4014} & \textbf{4.06} & \textbf{2.3581} & \textbf{10.57} \\
\midrule
\textbf{Diagnostic B: 150-Item Decoding Audit} & \textbf{HE (/15)} & \textbf{GSM (/120)} & \textbf{MATH (/15)} & \textbf{All (/150)} \\
\midrule
Stock Clover ($T = 1$, Non-Contig.\ LowConf) & 10 (66.7\%) & 110 (91.7\%) & 7 (46.7\%) & 127 (84.67\%) \\
Looped ($T = 2$, Non-Contig.\ LowConf) & 9 (60.0\%) & 85 (70.8\%) & 6 (40.0\%) & 100 (66.67\%) \\
Looped ($T = 2$, Contiguous Prefix) & 12 (80.0\%) & 101 (84.2\%) & 7 (46.7\%) & 120 (80.00\%) \\
Looped ($T = 2$, Self-Speculative $\delta{=}0.0$) & 12$^\star$ (80.0\%) & 111$^\star$ (92.5\%) & 8$^\star$ (53.3\%) & 131$^\star$ (87.33\%) \\
\bottomrule
\end{tabular}%
}
\end{table}

\section{Decontamination, Training Kernel, and CLI Reproducibility}
\label{app:training_repro}

\paragraph{Decontaminated Post-Training Corpora.}
All post-training prompts and completions pass a $10$-suite decontamination filter indexing all $295$ development items, all $318$ blind holdout items, full LongBench-v2 documents \citep{bai2024longbench}, MATH-500, ProofBench, and speed microbenchmark prompts ($289$ overlapping candidate prompts removed pre-rollout; zero ID, raw-SHA256, or masked-SHA256 overlaps across train, validation, development, and holdout splits). Pass-0 \textsc{SCA} trains on $292$ on-policy SGLang contrastive pairs ($262$ train / $30$ loss-check val) across five domains: graduate STEM multiple-choice ($77$), Olympiad math ($68$), CSP grids ($57$), multi-turn Bash and $16\text{K}$--$22.5\text{K}$ long-document tool use ($49$), and multi-constraint instruction following ($41$), pairing concise verified chosen traces (median $2{,}839$ tokens) against longer rejected spirals (median $3{,}788$ tokens). Drafter co-distillation and Gear~3 verifier-anchored cross-entropy train on $469$ verified $32\text{K}$-cap traces (max length $23{,}488$ tokens) and evaluate loss gates on $128$ held-out traces ($309{,}549$ clean, $45{,}621$ hard-fork, $33{,}470$ noisy, and $208{,}005$ boilerplate tokens).

\paragraph{Padding-Safe Block-Diffusion Attention Kernel and Protocol Check.}
Block-aligned training sequences contain pre-padding slots that valid tokens must never attend to. Our training attention kernel compacts active valid tokens into a padding-safe causal GQA SDPA fast path during clean-only passes and compiles two-stream block-diffusion \texttt{FlexAttention} backward with static tile shapes and integer role literals, avoiding dynamic-shape symbolic backward failures and recording zero \texttt{NaN} or OOM step skips across training runs. Separately, as a design sanity check rather than verification of the production runtime implementation, we model-checked an abstract finite-state $\text{TLA}^+$ protocol state machine \citep{lamport2002specifying} for speculative cache rollback and DDP recovery ($3{,}325$ reachable states across $6$ small configurations, $0$ invariant violations). Table~\ref{tab:app_memory_hparams} summarizes H200 memory budgets and hyperparameters, and Table~\ref{tab:app_repro_cli} lists CLI commands for end-to-end reproduction.

\begin{table}[!htb]
\centering
\footnotesize
\renewcommand{\arraystretch}{0.93}
\setlength{\tabcolsep}{3.0pt}
\caption{H200 BF16 memory footprint, adapter hyperparameters, and artifact SHA-256 prefixes.}
\label{tab:app_memory_hparams}
\resizebox{\columnwidth}{!}{%
\begin{tabular}{@{}lll@{}}
\toprule
\textbf{Category} & \textbf{Parameter / Artifact} & \textbf{Value} \\
\midrule
\multirow{5}{*}{H200 HBM} & Base Backbone (\texttt{Clover-35B-A3B-Preview}, BF16) & $64.56\,\text{GiB}$ ($92.9\%$ routed MoE) \\
& Gear~2 Verifier $\Delta W_{p_0}$ (In-Place FP32 Merge) & $+0.00\,\text{GiB}$ extra VRAM \\
& Gear~1 Block Drafter ($64$ Core BF16 Tensors) & $+1.05\,\text{GiB}$ shadow HBM \\
& Gear~3 Sparse Refiner ($L_{12..39}$ BF16 + $3$ Portals) & $+1.22\,\text{GiB}$ shadow HBM \\
& Total Extra Adapter HBM (\TRIDENTTwoG{} / \TRIDENTThreeG{}) & $+1.05\,\text{GiB}$ / $+2.27\,\text{GiB}$ \\
\midrule
\multirow{4}{*}{Adapter Ranks} & Core $L_{12..27}$ Verifier Rank ($r_{\text{core}}$ / $r_{\text{shared}}$; $\alpha$) & $r{=}32$ / $r_{\text{sh}}{=}64$; $\alpha{=}64$ \\
& Coda $L_{31,35,39}$ Verifier Rank ($r_{\text{coda}}$; $\alpha$) & $r{=}16$; $\alpha{=}32$ \\
& Gear~1 Drafter $L_{12..27}$ Rank ($r_d$; $\alpha_d$; $\gamma$) & $r_d{=}16$; $\alpha_d{=}32$; $\gamma{=}0.25$ \\
& Gear~3 Depthwise Portals (Sites; Sources; Prior) & $L_{12,20,28}$; $S{=}3$; $b_0{=}1.0$ \\
\midrule
\multirow{3}{*}{Post-Training} & Verifier \textsc{SCA} ($\beta$, $\lambda_{\text{anc}}$, steps, LR) & $1.80$, $0.25$, $50\;\text{st}$, $2.5{\times}10^{-6}$ \\
& Drafter Co-Distillation (teacher, steps, traces) & $W_{\text{verify}}^{(1)}$, $45\;\text{st}$, $469$ ($32\text{K}$) \\
& Gear~3 Pure-CE ($\lambda_{\text{eos}}, \lambda_{\text{boil}}, \lambda_{\text{int}}$, step) & $1.0, 1.0, 0.50$; Step~$20/25$ \\
\midrule
\multirow{3}{*}{Artifact SHA-256} & \texttt{slot\_pass0\_base\_deltas.safetensors} & \texttt{006b79193d7f...25fa1fb17c} \\
& \texttt{slot1\_draft\_deltas.safetensors} & \texttt{963471809766...d224970} \\
& \texttt{slot0\_verify\_deltas.safetensors} & \texttt{225d25000313...c77fbd47} \\
\bottomrule
\end{tabular}%
}
\end{table}

\begin{table}[!htb]
\centering
\footnotesize
\renewcommand{\arraystretch}{0.94}
\setlength{\tabcolsep}{2.8pt}
\caption{Consolidated CLI commands and environment flags for reproducing \TRIDENT{} serving modes, mechanistic audits, and paired statistical tests.}
\label{tab:app_repro_cli}
\resizebox{\columnwidth}{!}{%
\begin{tabular}{@{}ll@{}}
\toprule
\textbf{Workflow} & \textbf{Command / Runtime Configuration} \\
\midrule
Install Overlay & \texttt{python3 -m clover\_loop.sglang\_dual\_slot -{}-apply-overlay <sglang\_py>} \\
\TRIDENTTwoG{} (BF16) & \texttt{CLOVER\_VERIFY\_MODE=slot0\_t1 CLOVER\_DRAFT\_SCALE=0.25} \\
\TRIDENTThreeG{} (Comp.) & \texttt{CLOVER\_VERIFY\_MODE=alodlm\_t2 CLOVER\_ALODLM\_THRESHOLD=0.10} \\
& \texttt{CLOVER\_ALODLM\_COMPACT\_SUBBATCH=1 CLOVER\_DRAFT\_SCALE=0.25} \\
Block Loop Audit & \texttt{python3 scripts/probe\_e\_draft\_block\_loop.py -{}-block-sizes 32,16} \\
Bifurcation Audit & \texttt{python3 scripts/probe\_a\_first\_divergence.py} \\
Holdout \& Stats & \texttt{python3 scripts/compute\_paired\_stats.py -{}-runs-a ... -{}-runs-b ...} \\
Unit Parity Suite & \texttt{pytest tests/} \\
\bottomrule
\end{tabular}%
}
\end{table}

\section{Complete Development-Set Ledger and Collision Audit}
\label{app:collisions}

Table~\ref{tab:app_full_waves} archives all $17$ primary single-GPU Official Clover SGLang model/adapter configurations ($\delta = 0.60$, $1{\times}\text{H200}$) evaluated on the $295$-item development set (complemented by the $4$ interior fixed-horizon schedules in Table~\ref{tab:horizon_curve}, totaling $21$ single-GPU full-dev evaluations). Table~\ref{tab:app_collisions} breaks down $2$-gram stutter collisions and unclosed \texttt{<think>} counts across all six non-Terminal suites ($265$ items); duplicate \texttt{<think>}, word-triplet stutters, and function-call stutters are $0/265$ across all evaluated configurations.

\begin{table*}[t]
\centering
\footnotesize
\renewcommand{\arraystretch}{0.92}
\setlength{\tabcolsep}{2.7pt}
\caption{Complete $17$-configuration primary single-GPU Official Clover SGLang development-set ledger ($N = 295$, $\delta = 0.60$, $1{\times}\text{H200}$; plus $4$ interior horizon cutoffs in Table~\ref{tab:horizon_curve} for $21$ single-GPU dev runs total). Boldface is reserved strictly for best runtime/hygiene metrics.}
\label{tab:app_full_waves}
\resizebox{\textwidth}{!}{%
\begin{tabular}{@{}ll*{18}{r}@{}}
\toprule
& & \multicolumn{2}{c}{\textbf{Dev Aggregate}} & & \multicolumn{3}{c}{\textbf{Short-512}} & \multicolumn{3}{c}{\textbf{Steady-512}} & \multicolumn{2}{c}{\textbf{Hygiene}} & \multicolumn{7}{c}{\textbf{Suite Correct Counts ($N = 295$)}} \\
\cmidrule(lr){3-4}\cmidrule(lr){6-8}\cmidrule(lr){9-11}\cmidrule(lr){12-13}\cmidrule(l){14-20}
\textbf{Development Configuration} & \textbf{Mechanism Summary} & \textbf{Micro (/295)} & \textbf{Macro} & \textbf{Wall} & \textbf{Dec} & \textbf{E2E} & \textbf{\texttt{e2e\_s}} & \textbf{Dec} & \textbf{E2E} & \textbf{\texttt{accL}} & \textbf{Coll} & \textbf{Uncl} & \textbf{Term} & \textbf{BFCL} & \textbf{IFB} & \textbf{Zeb} & \textbf{LCR} & \textbf{GPQA} & \textbf{AIME} \\
\midrule
Official SGLang Stock & Frozen Stock 2-Gear ($\delta{=}0.60$) & 207 (70.17\%) & 70.55 & 609.9s & 442.3 & 191.5 & 3.667 & 688.4 & 532.9 & 9.02 & 13 & 46 & 24 & 35 & 45 & 27 & 17 & 38 & 21 \\
\midrule
Frozen Verifier + 1-Tok Mix ($0.20$) & Stock G2 + Early G3 ($M{=}0.60$) & 206 (69.83\%) & 70.67 & 625.8s & 449.4 & 189.0 & 3.927 & 821.5 & 599.9 & 11.57 & 12 & 41 & 26 & 37 & 43 & 26 & 16 & 36 & 22 \\
Frozen Verifier + 9:-1 RPO G3 & Stock G2 + Co-Inflated RPO G3 & 209 (70.85\%) & 71.62 & 639.2s & 442.0 & 189.3 & 3.993 & 822.8 & 600.3 & \textbf{11.70} & \textbf{10} & 44 & 26 & 37 & 43 & 30 & 16 & 36 & 21 \\
Frozen-Verifier Draft & Adapted Draft + Frozen Stock G2 & 208 (70.51\%) & 71.43 & 630.1s & 413.4 & 196.8 & 4.020 & 692.7 & 525.7 & 9.57 & 14 & 42 & 26 & 35 & 45 & 30 & 15 & 34 & 23 \\
Frozen Verifier + Blended G3 & Stock G2 + $0.50$-Blend G3 ($M{=}0.60$) & 212 (71.86\%) & 72.43 & 627.4s & 421.7 & 198.7 & 3.971 & 791.1 & 580.7 & 11.01 & 14 & 38 & 25 & 39 & 44 & 32 & 16 & 35 & 21 \\
\midrule
\TRIDENTTwoG{} & In-Place SCA G2 + $\gamma{=}0.25$ G1 & 216 (73.22\%) & 73.98 & 560.0s & 450.6 & 187.5 & 3.599 & \textbf{824.3} & \textbf{609.5} & 10.78 & 13 & \textbf{36} & 28 & 33 & 47 & 29 & 14 & 39 & 26 \\
Sequential Double-DPO ($M{=}0.60$) & In-Place SCA + DPO G3 ($M{=}0.60$) & 203 (68.81\%) & 68.95 & 677.7s & 418.8 & 172.6 & 3.841 & 727.7 & 550.6 & 10.61 & 13 & 39 & 23 & 35 & 42 & 30 & 14 & 37 & 22 \\
Stock Draft (Unadapted G1) & Step-30 SCA G2 + Unadapted Stock G1 & 201 (68.14\%) & 67.60 & \textbf{555.6s} & \textbf{501.2} & 192.3 & \textbf{3.349} & 810.7 & 604.3 & 10.45 & 23 & 45 & 23 & 36 & 43 & 27 & 13 & 38 & 21 \\
Double-DPO Mid-Step ($M{=}0.20$) & In-Place SCA + Step-30 DPO G3 & 204 (69.15\%) & 69.29 & 579.9s & 449.8 & 196.0 & 3.715 & 708.6 & 540.4 & 9.71 & 12 & 37 & 22 & 35 & 46 & 30 & 15 & 34 & 22 \\
Uncontracted Draft ($\gamma{=}1.0$) & In-Place SCA + $\gamma{=}1.0$ Co-Distilled G1 & 202 (68.47\%) & 69.79 & 562.1s & 420.3 & \textbf{213.8} & 4.191 & 759.1 & 573.3 & 10.19 & 15 & 39 & 26 & 31 & 42 & 29 & 16 & 36 & 22 \\
Double-DPO Low-Margin ($M{=}0.15$) & In-Place SCA + DPO G3 ($M{=}0.15$) & 206 (69.83\%) & 69.45 & 618.7s & 405.2 & 200.7 & 4.324 & 721.9 & 547.8 & 10.19 & 13 & 38 & 21 & 33 & 44 & 29 & 14 & 41 & 24 \\
Stock-Blended Portal G3 ($M{=}0.18$) & In-Place SCA + Stock-Blended G3 & 210 (71.19\%) & 71.88 & 639.1s & 437.2 & 182.1 & 3.729 & 797.6 & 588.4 & 10.89 & 14 & 41 & 24 & 33 & 45 & 33 & 17 & 37 & 21 \\
Draft $\gamma{=}0.35$ + Blended G3 & In-Place SCA + $\gamma{=}0.35, M{=}0.12$ & 210 (71.19\%) & 70.93 & 622.5s & 439.6 & 196.5 & 3.818 & 658.4 & 509.0 & 9.39 & 15 & 41 & 24 & 34 & 47 & 31 & 14 & 38 & 22 \\
Pure-CE Sparse G3 ($M{=}0.06$) & In-Place SCA + Pure-CE G3 ($1.9\%$) & 207 (70.17\%) & 70.24 & 595.4s & 428.1 & 178.2 & 3.805 & 804.3 & 595.0 & 10.89 & 16 & 43 & 26 & 35 & 45 & 28 & 15 & 38 & 20 \\
\TRIDENTThreeG{} ($M{=}0.10$) & In-Place SCA + Pure-CE G3 ($2.3\%$) & 215 (72.88\%) & 73.24 & 603.5s & 427.6 & 176.4 & 3.843 & 802.8 & 594.9 & 10.89 & 15 & 42 & 27 & 36 & 48 & 32 & 16 & 36 & 20 \\
\midrule
Post-\texttt{</think>} Switch & 2G in \texttt{<think>} $\to$ 3G Post ($0.08\%$) & 209 (70.85\%) & 71.67 & 570.8s & 432.6 & 180.7 & 3.753 & 807.4 & 592.4 & 10.89 & 14 & 44 & 25 & 33 & 46 & 28 & 16 & 37 & 24 \\
Control-Token Lock & Pass-0 LSE EOS/Stop Floor ($2.23\%$) & 207 (70.17\%) & 70.48 & 599.0s & 364.7 & 157.4 & 4.308 & 803.1 & 591.4 & 10.89 & 15 & 44 & 23 & 36 & 45 & 30 & 17 & 36 & 20 \\
\bottomrule
\end{tabular}%
}
\end{table*}

\begin{table}[!htb]
\centering
\footnotesize
\renewcommand{\arraystretch}{0.93}
\setlength{\tabcolsep}{2.4pt}
\caption{Per-suite $2$-gram stutter (\texttt{st2}) and unclosed \texttt{<think>} (\texttt{uncl}) breakdown across $265$ single-turn development items (\textbf{Portal G3} denotes \emph{Stock-Blended Portal G3 ($M{=}0.18$)} in Table~\ref{tab:app_full_waves}). Duplicate \texttt{<think>}, word-triplet, and function-stutter rates are $0/265$ on all arms.}
\label{tab:app_collisions}
\resizebox{\columnwidth}{!}{%
\begin{tabular}{@{}lrrrrrrrrrr@{}}
\toprule
& \multicolumn{2}{c}{\textbf{Stock}} & \multicolumn{2}{c}{\textbf{Portal G3}} & \multicolumn{2}{c}{\textbf{\TRIDENTTwoG{}}} & \multicolumn{2}{c}{\textbf{\TRIDENTThreeG{}}} & \multicolumn{2}{c}{\textbf{Post-Switch}} \\
\cmidrule(lr){2-3}\cmidrule(lr){4-5}\cmidrule(lr){6-7}\cmidrule(lr){8-9}\cmidrule(l){10-11}
\textbf{Development Suite} & \textbf{\texttt{st2}} & \textbf{\texttt{uncl}} & \textbf{\texttt{st2}} & \textbf{\texttt{uncl}} & \textbf{\texttt{st2}} & \textbf{\texttt{uncl}} & \textbf{\texttt{st2}} & \textbf{\texttt{uncl}} & \textbf{\texttt{st2}} & \textbf{\texttt{uncl}} \\
\midrule
BFCL-v4 ($N = 50$) & 0 & 0 & 0 & 1 & 0 & 0 & 0 & 0 & 0 & 0 \\
IFBench ($N = 60$) & 0 & 6 & 3 & 5 & 1 & 2 & 1 & 5 & 3 & 3 \\
ZebraLogic ($N = 40$) & 0 & 8 & 0 & 6 & 0 & 7 & 0 & 8 & 0 & 11 \\
AA-LCR $16\text{K}$--$32\text{K}$ ($N = 25$) & 4 & 4 & 4 & 3 & 5 & 6 & 4 & 2 & 4 & 6 \\
GPQA Diamond ($N = 60$) & 4 & 21 & 3 & 17 & 3 & 18 & 4 & 18 & 4 & 17 \\
AIME 2024/25 ($N = 30$) & 5 & 7 & 4 & 9 & 4 & 3 & 6 & 9 & 3 & 7 \\
\midrule
\textbf{Total (/265)} & \textbf{13} & 46 & 14 & 41 & \textbf{13} & \textbf{36} & 15 & 42 & 14 & 44 \\
\bottomrule
\end{tabular}%
}
\end{table}

\section{BD-GDN Transition Spectrum and Diagnostic Controls}
\label{app:probes}

Consider the BD-GDN recurrence $S_t = \alpha_t S_{t-1}(I_{d_k} - \beta_t \hat{k}_t \hat{k}_t^\top) + \beta_t v_t \hat{k}_t^\top$ (Eq.~\eqref{eq:gdn_update}, $\|\hat{k}_t\|_2 = 1$). Along any shared $m$-step continuation $(\alpha_j, \beta_j, \hat{k}_j, v_j)_{j=\tau+1}^{\tau+m}$ following a policy switch at step $\tau$, affine write terms cancel identically, so a state mismatch $\mathcal{E}_\tau \triangleq S_\tau^{\text{pre}} - S_\tau^{\text{post}}$ propagates linearly via
\begin{align}
    \mathcal{E}_{\tau+m} &= \mathcal{E}_\tau \Phi_{\tau \to \tau+m}, \nonumber \\[-1pt]
    \Phi_{\tau \to \tau+m} &\triangleq \prod_{j=\tau+1}^{\tau+m}\!\alpha_j\bigl(I_{d_k} - \beta_j \hat{k}_j \hat{k}_j^\top\bigr).
    \label{eq:householder_prop}
\end{align}
Because each factor $(I_{d_k} - \beta_j \hat{k}_j \hat{k}_j^\top)$ has $d_k - 1 = 127$ unit eigenvalues on $\hat{k}_j^\perp$, unaddressed directions at step $j$ decay via scalar $\alpha_j$, whereas repeatedly addressed key directions contract more strongly. Three scope limits govern Eq.~\eqref{eq:householder_prop}: (i) $\hat{k}_j^\perp$ rotates across steps $j$, so single-step $127$-dimensional unit eigenspaces do not imply a time-invariant $127$-dimensional subspace across long products; (ii) after trajectories diverge, subsequent tokens and gates $(\alpha_j, \beta_j, \hat{k}_j, v_j)$ differ so affine write terms no longer cancel; and (iii) because Gear~3 is zero-writeback, cross-schedule state differences enter indirectly through discrete token-history divergence rather than direct Pass-1 state writes. Table~\ref{tab:app_probe_p1} thus characterizes baseline BD-GDN state persistence via the FP64 singular-value spectrum of $\Phi_{\tau \to \tau+m}$ across $21$ layers ($L_{12..38}$, $d_k = 128$) and $15$ stratified H200 trajectories ($5$ AIME, $5$ ZebraLogic, $5$ IFBench). Columns $2$--$4$ report \emph{head-wise means} ($\operatorname{mean}_h[\prod \alpha_j]$, $\operatorname{mean}_h[\sigma_{\max}]$, $\operatorname{mean}_h[\sigma_{\min}]$), whereas column $5$ reports the \emph{per-head median regularized singular-value ratio} $\operatorname{median}_h[\sigma_{\max}(\Phi_h) / \max(\sigma_{\min}(\Phi_h), 10^{-12})]$ (clamping only the denominator, so values approach $1$ once $\sigma_{\max}$ also decays near $10^{-12}$ at $m = 1{,}024$, unlike an unclamped condition number). Table~\ref{tab:app_probes_p2_p3} details the $130$-item diagnostic controls (\S\ref{sec:trajectory_bifurcation}).

\begin{table}[!htb]
\centering
\footnotesize
\renewcommand{\arraystretch}{0.93}
\setlength{\tabcolsep}{2.4pt}
\caption{Empirical BD-GDN transition spectrum ($L_{12..38}$, $d_k = 128$), semantic gate pulse, and GQA \texttt{<think>}-KV attention share across $15$ stratified H200 trajectories. Columns $2$--$4$ report means across layer-heads $h$, whereas column $5$ reports the per-head median regularized singular-value ratio $\operatorname{median}_h[\sigma_{\max} / \max(\sigma_{\min}, 10^{-12})]$. $\text{Ret}_{\text{mid}}$ and $\text{Ret}_{\text{end}}$ report empirical $\|\mathcal{E}_{\tau+m}\|_F / \|\mathcal{E}_\tau\|_F$ retention mid-\texttt{<think>} vs.\ across \texttt{</think>}.}
\label{tab:app_probe_p1}
\resizebox{\columnwidth}{!}{%
\begin{tabular}{@{}rrrrrrr@{}}
\toprule
$m$ & $\operatorname{mean}_h[\prod \alpha_j]$ & $\operatorname{mean}_h[\sigma_{\max}]$ & $\operatorname{mean}_h[\sigma_{\min}]$ & $\operatorname{median}_h[\frac{\sigma_{\max}}{\max(\sigma_{\min},10^{-12})}]$ & $\text{Ret}_{\text{mid}}$ & $\text{Ret}_{\text{end}}$ \\
\midrule
\SpectrumRows
\midrule
\multicolumn{7}{@{}l@{}}{\textbf{BD-GDN Gate Pulse ($\bar{\alpha} / \bar{\beta}$):} \texttt{<think>} int.\ $0.841 / 0.369 \to \texttt{\textbackslash n\textbackslash n}\;0.717 / 0.374 \to \texttt{</think>}\;0.617 / 0.523$} \\
\multicolumn{7}{@{}l@{}}{\textbf{GQA \texttt{<think>}-KV Attention:} Pre-\texttt{</think>} $89.1\%$ $\;\big|\;$ Post-\texttt{</think>} Pass-0 $62.5\%$, Pass-1 $66.3\%$} \\
\bottomrule
\end{tabular}%
}
\end{table}

\begin{table}[!htb]
\centering
\footnotesize
\renewcommand{\arraystretch}{0.93}
\setlength{\tabcolsep}{2.1pt}
\caption{Diagnostic counterfactuals on the $130$-item three-suite subset (IFBench-$60$, ZebraLogic-$40$, AIME-$30$; $1{\times}\text{H200}$, $\delta = 0.60$). \textbf{Retr.}\ counts intra-block non-argmax rollbacks.}
\label{tab:app_probes_p2_p3}
\resizebox{\columnwidth}{!}{%
\begin{tabular}{@{}lrrrrrrrr@{}}
\toprule
\textbf{Diagnostic Configuration} & \textbf{IFB} & \textbf{Zeb} & \textbf{AIME $[w/n]$} & \textbf{Micro (/130)} & \textbf{Macro} & \textbf{Trig} & \textbf{Retr.} & \textbf{Wall} \\
\midrule
\DiagnosticSubsetRows
\bottomrule
\end{tabular}%
}
\end{table}

\end{document}